\documentclass{article}
\usepackage{iclr2027_conference,times}

\usepackage{amsmath,amsfonts,bm}

\def\eqref#1{equation~\ref{#1}}

\def\1{\bm{1}}

\def\va{{\bm{a}}}

\def\vc{{\bm{c}}}
\def\vd{{\bm{d}}}
\def\ve{{\bm{e}}}

\def\vo{{\bm{o}}}

\def\vv{{\bm{v}}}
\def\vw{{\bm{w}}}
\def\vx{{\bm{x}}}

\def\vz{{\bm{z}}}

\def\mI{{\bm{I}}}
\def\mJ{{\bm{J}}}

\def\mT{{\bm{T}}}

\DeclareMathAlphabet{\mathsfit}{\encodingdefault}{\sfdefault}{m}{sl}
\SetMathAlphabet{\mathsfit}{bold}{\encodingdefault}{\sfdefault}{bx}{n}

\newcommand{\E}{\mathbb{E}}

\usepackage{hyperref}
\usepackage{url}
\usepackage{graphicx}
\usepackage{amssymb}
\usepackage{mathtools}
\usepackage{bbm}
\usepackage{booktabs}
\usepackage{algorithm}
\usepackage{algpseudocode}
\usepackage{todonotes}
\usepackage{multirow}
\usepackage{array}
\usepackage{wrapfig}
\newcolumntype{C}[1]{>{\centering\arraybackslash}m{#1}}

\newtheorem{theorem}{Theorem}

\newtheorem{proof}{Proof}

\newtheorem{corollary}{Corollary}

\title{Robustness Margins for Local Visual\\ Perturbations in Vision–Language-Action Policies with Flow Matching}

\iclrfinalcopy
\author{Matthew H.~Taylor, Hongzhan Yu \& Sicun Gao \\
  University of California, San Diego \\
  \texttt{mat028@ucsd.edu}  \\
}

\begin{document}

\maketitle

\begin{abstract}
Vision-language-action (VLA) policies often remain effective under visual disturbances such as changes in lighting, but it is not well understood why their behavior is insensitive to some perturbations and highly sensitive to others. As a first step toward understanding this robustness, we study a more local question: given a fixed observation and a perturbation to its visual conditioning, how much can the distribution of executed action chunks change? We formulate this question probabilistically and derive a local bound on the shift of the action distribution under small perturbations. The bound depends on the magnitude and direction of the input perturbation together with the sensitivity of the policy’s flow to its conditioning variable, characterized through the Jacobian. This provides a way to relate perturbations in observation space to changes in the distribution of sampled actions without making assumptions about downstream task success. We empirically study this relationship in LIBERO using several classes of visual perturbations and compare the predicted sensitivity with the observed shifts in action distributions. Our results provide an initial framework for analyzing VLA robustness through the geometry of how conditioning perturbations propagate through the generative action policy.
\end{abstract}

\section{Introduction}
\label{sec:introduction}

Vision-language-action (VLA) policies combine visual and language understanding with continuous robot control, demonstrating increasingly broad manipulation capabilities across tasks, environments, and embodiments \citep{kim2024openvlaopensourcevisionlanguageactionmodel, octomodelteam2024octoopensourcegeneralistrobot, black2026pi0visionlanguageactionflowmodel, intelligence2025pi05visionlanguageactionmodelopenworld, nvidia2025gr00tn1openfoundation}. 
Their deployment makes robustness to observation changes a central concern. In policies that execute action chunks open-loop between observations, a visual disturbance can affect several successive commands before the policy receives new feedback \citep{black2026pi0visionlanguageactionflowmodel}. 
Systematic evaluations have revealed substantial performance degradation under changes in viewpoint, lighting, and other input conditions \citep{fei2025liberoplusindepthrobustnessanalysis}
and motivated robust training and test-time mitigation strategy~\citep{guo2026robustvlarobustnessvisionlanguageactionmodel, kwok2026scalingverification}.
These empirical advances leave a complementary question: \textit{under what conditions can we establish a provable robustness margin for a trained VLA?} A useful starting point is the local case: for a fixed observation and a specified natural visual perturbation, can we rigorously bound the change in the policy's action distribution and the probability of retaining its typical behavior?

Establishing such a bound is difficult because action generation is inherently probabilistic. Flow-matching VLAs such as $\pi_{0.5}$, GR00T N1, and SmolVLA generate continuous action chunks by iteratively transforming random initial noise, conditioned on visual observations, language, and robot state \citep{intelligence2025pi05visionlanguageactionmodelopenworld, nvidia2025gr00tn1openfoundation, shukor2025smolvlavisionlanguageactionmodelaffordable}. A visual perturbation first changes the latent context produced by the vision-language backbone and then modifies the velocity field throughout the action-generating flow \citep{lipman2023flowmatchinggenerativemodeling}. Its effect therefore depends on both the perturbation direction and the sampled flow trajectory. Standard neural-network robustness certificates bound deterministic outputs over input uncertainty sets, for example to establish classification invariance \citep{pmlr-v80-wong18a, gowal2019effectivenessintervalboundpropagation}. Here, we must additionally account for how conditioning changes propagate through iterative sampling and alter an entire action distribution. Bounding only the magnitude of the context change loses directional information, while a bound covering every direction in a context ball must account for sensitive directions that may not arise from the specified visual perturbation.

\begin{figure}[t]
    \centering
    \includegraphics[width=\linewidth]{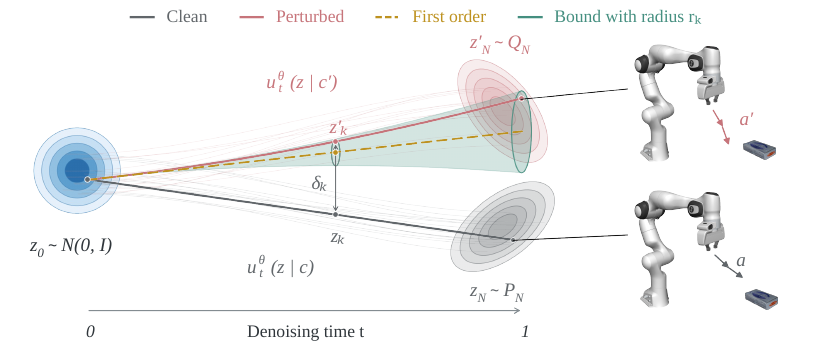}
    \caption{
    \textbf{Bounding how visual perturbations change robot actions generated from flow-matching.}
    From the same Gaussian noise, perturbed conditioning $c'$ (top) and clean conditioning $c$ (bottom) lead to different action distributions, $Q_N$ and $P_N$. The yellow dashed curve predicts the perturbed trajectory to first order, and the green tube bounds its deviation from this prediction with radius $r_k$.
    At step $k$, the trajectories differ by $\delta_k=z'_k-z_k$. Robot arrows illustrate the corresponding executed action chunks.}
    \label{fig:teaser}
    \vspace{-8.5pt}
\end{figure}

In this paper, we derive a rigorous, direction-dependent bound on the Wasserstein-2 distance between clean and perturbed action distributions under local smoothness and curvature assumptions. We fix the observation, language instruction, and robot state, and measure the context displacement by evaluating the vision-language backbone on the clean and perturbed images. Coupling the two samplers through shared initial noise lets us separate the action displacement into a first-order response, propagated through clean-trajectory Jacobians, and a nonlinear remainder. We bound this remainder by recursively constructing tubes around the first-order prediction and controlling curvature within them, without evaluating perturbed flow trajectories. The construction retains the measured perturbation direction while accounting for uncertainty in the resulting state displacement. We then combine the distribution-shift bound with a standard optimal-transport probability bound \citep{blanchet2017quantifyingdistributionalmodelrisk} to lower-bound the probability that perturbed actions remain in a region typical of the clean policy. Accounting for the predicted mean translation can tighten this probability bound. The resulting guarantee concerns local action behavior; connecting it to closed-loop task success requires additional analysis.

We evaluate the bounds on a $\pi_{0.5}$ policy finetuned on LIBERO \citep{liu2023liberobenchmarkingknowledgetransfer} using 
six visual perturbation families: global brightness and contrast, and patch-wise noise, blur, saturation and warping. We compare numerical estimates of our bounds with shared-noise action displacements, empirical Wasserstein-2 distances, and observed coverage of a clean-action region. Perturbations of similar context magnitude produce substantially different action shifts: at one matched magnitude, patch noise produces more than 6 times the shift of contrast. For small context changes, the tube-based estimate closely tracks the measured shift, whereas unrestricted curvature estimates are substantially larger. Translation adjustment also gives tighter estimates of clean-region retention. At larger magnitudes, nonlinear effects make the estimates increasingly conservative, sometimes uninformative even when observed retention remains high. These computations use sampled trajectories and numerical curvature searches, so they evaluate the theoretical bounds' practical behavior without constituting certified numerical guarantees.

Our contributions are threefold. First, we derive a directional Wasserstein-2 bound using clean flow trajectories and recursive curvature control (Section~\ref{sec:robustness_bound}). Second, we bound clean-action retention probability, with a refinement accounting for predicted translation (Section~\ref{sec:probabilistic_bound}). Third, we evaluate six visual perturbation families, comparing numerical bounds with observed action shifts and retention to identify their accuracy and limitations (Sections~\ref{sec:experiments} and~\ref{sec:results_and_analysis}).

\section{Related Work}
\label{sec:related_work}

\paragraph{Data scale and generalization in robot policies.}
A major driver of recent progress in robot learning has been the increasing scale and diversity of training data, following earlier developments in language and vision \citep{kaplan2020scalinglawsneurallanguage, huh2016makesimagenetgoodtransfer}. Open X-Embodiment aggregates data across robot tasks and embodiments \citep{embodimentcollaboration2025openxembodimentroboticlearning}, while DROID collects in-the-wild manipulation data across diverse scenes and tasks \citep{khazatsky2025droidlargescaleinthewildrobot}. Models such as $\pi_0$, $\pi_{0.5}$, and GR00T N1 further combine heterogeneous robot data with pretrained visual and language representations \citep{black2026pi0visionlanguageactionflowmodel, intelligence2025pi05visionlanguageactionmodelopenworld, nvidia2025gr00tn1openfoundation}. Broader training coverage can support generalization, but data scale alone does not characterize how a trained policy responds to a particular observation change.

\paragraph{Improving robustness through training data and adaptation.}
LIBERO evaluates knowledge transfer across language-conditioned manipulation tasks, including changes in spatial configurations, objects, and goals \citep{liu2023liberobenchmarkingknowledgetransfer}. LIBERO-Plus expands its environmental and observational diversity through systematic perturbations, providing both a more realistic evaluation benchmark and an augmented training dataset \citep{fei2025liberoplusindepthrobustnessanalysis}. Its experiments expose robustness gaps under these changes and show that training on the expanded data substantially improves performance. Robustness also depends on how a policy is trained and adapted. \citet{guo2026robustvlarobustnessvisionlanguageactionmodel} introduce RobustVLA, which modifies flow-matching training to improve robustness to input perturbations and worst-case action noise. \citet{li2026vlamodelsgeneralizablethink} improve viewpoint robustness through lightweight adaptation of visual tokens or the visual encoder, keeping the remaining policy fixed. Our work complements these approaches by analyzing how a measured conditioning change propagates through an already trained action model.

\paragraph{Generative action policies and approximation bounds.}
Diffusion and flow matching models learn to transform samples from a simple noise distribution into samples from a target data distribution \citep{ho2020denoisingdiffusionprobabilisticmodels, lipman2023flowmatchinggenerativemodeling}. Diffusion Policy adapts this approach to robotic control by generating action sequences conditioned on visual observations \citep{chi2024diffusionpolicyvisuomotorpolicy}. Models such as $\pi_0$, $\pi_{0.5}$, GR00T N1, and SmolVLA use flow matching to generate continuous action chunks \citep{black2026pi0visionlanguageactionflowmodel, intelligence2025pi05visionlanguageactionmodelopenworld, nvidia2025gr00tn1openfoundation, shukor2025smolvlavisionlanguageactionmodelaffordable}. Theoretical work examines how accurately these generative models approximate their target distributions. For diffusion models with stochastic sampling, convergence analyses relate score-estimation and discretization errors to error in the generated distribution, establishing polynomial guarantees under suitable assumptions \citep{pmlr-v201-lee23a, benton2024nearlydlinearconvergencebounds}. For deterministic flow-matching sampling, \citet{benton2024errorboundsflowmatching} derive Wasserstein-2 bounds in terms of velocity-field approximation error and regularity assumptions. Our work instead studies how the generated distribution changes at finite sampling steps at inference time when the conditioning of a trained model is perturbed.


\section{Preliminaries}
\label{sec:preliminaries}

\paragraph{Conditional Flow Matching.}
Let $p_{\mathrm{data}}(x,c)$ denote a data distribution over samples $x$ and conditioning variables $c$. Conditional flow matching~\citep{lipman2023flowmatchinggenerativemodeling} learns a time-dependent velocity field \(u^\theta_t(z_t \mid c)\) that transports samples from a reference distribution $p_0$ toward the conditional data distribution
$p_{\mathrm{data}}(x \mid c)$.
Using the linear probability path,
\begin{align}
    z_t = (1-t)z_0 + tx, \qquad 
    z_0 \sim p_0, \qquad 
    t \sim \mathcal{U}[0, 1],
\end{align}
the target velocity is \(x - z_0\),
yielding the standard objective

\begin{equation}
    \mathcal{L}_{\mathrm{CFM}}(\theta)
    =
    \mathbb{E}
    _{\substack{(x,c)\sim p_\mathrm{data},\\z_0\sim p_0,\,t\sim\mathcal{U}[0, 1]}}
    \left[
        \left\|
            u_t^\theta(z_t \mid c)
            -
            (x-z_0)
        \right\|_2^2
    \right].
\end{equation}

At inference time, the learned velocity field defines the conditional ordinary differential equation $dz_t/dt=u_t^\theta(z_t\mid c)$, 
initialized with $z_0\sim p_0$.
We consider an \(N\)-step Euler discretization with
$t_k=k/N$, $h=1/N$, and define the one-step map

\begin{equation}
    \psi_k(z \mid c)
    \coloneqq
    z
    +
    h\,u_{t_k}^\theta(z \mid c).
    \label{eq:flow_mapping}
\end{equation}
The flow sampling trajectory is then $z_{k+1}=\psi_k(z_k\mid c)$ for $k=0,\ldots,N-1$. Along a clean flow trajectory, denote the state and context Jacobians of the Euler map by
\begin{align}
        \mJ_k^z
        &\coloneqq
        \nabla_{\vz}\psi_k(\vz_k\mid\vc)
        =
        \mI+h\nabla_{\vz}u_{t_k}^{\theta}(\vz_k\mid\vc),\\
        \mJ_k^c
        &\coloneqq
        \nabla_{\vc}\psi_k(\vz_k\mid\vc)
        =
        h\nabla_{\vc}u_{t_k}^{\theta}(\vz_k\mid\vc).
    \label{eq:clean_flow_jacobians}
\end{align}
For a twice continuously differentiable vector-valued function \(f\), 
let $\nabla^2f(\vx)[\vv,\vw]$ be the Hessian of \(f\) evaluated along directions \(\vv\) and \(\vw\). For vector inputs and outputs, its $i$th component is $\bigl(\nabla^2f(\vx)[\vv,\vw]\bigr)_i=\vv^\top\nabla^2f_i(\vx)\vw$ for $i=1,\ldots,m$.
The same derivative notation applies to tensor inputs and outputs.

\paragraph{Vision-Language-Action Policy.}
We consider a VLA policy following the architecture of $\pi_{0.5}$ \citep{intelligence2025pi05visionlanguageactionmodelopenworld}. 
An observation $o=(I^{1:M},\ell,q)$ contains camera images $I^{1:M}$,
a language instruction $\ell$, 
and robot proprioception \(q\).
The vision--language backbone maps this multimodal input to the context supplied to the flow-matching action head, 
\(\vc = \mathrm{VLM}(o)\).
For \(\pi_{0.5}\), \(\vc\) consists of the layerwise key-value representations of the multimodal prefix.

The flow-matching policy head generates an action chunk by transporting an initial noise sample \(\vz_0\) through the learned velocity field conditioned on the context \(\vc\).
The flow states \(\vz_k\), \(k < N\),
represent intermediate stages of the generative transport,
while the terminal state \(\vz_N\) is the generated action chunk sampled from the learned conditional action distribution.
Only a subset of the terminal chunk is executed.
Let \(S\) denote the corresponding linear selection operator that extracts the executed time steps and action coordinates from \(\vz_N\).
The executed action is \(\va = S\vz_N\).

\section{Robustness Bound}
\label{sec:robustness_bound}

We characterize the local effect of a specified visual perturbation on the executed-action distribution of a flow-matching VLA.
With language and proprioception fixed, 
a clean observation \(\vo\) and its perturbed counterpart \(\vo^{\prime}\) induce the contexts
\begin{equation}
    \vc = VLM(\vo),\qquad
    \vc^{\prime}
    =
    VLM(\vo^{\prime})
    =
    \vc+\Delta\vc.
    \label{eq:context_perturbation}
\end{equation}
Our analysis bounds the induced distribution shift using the measured context displacement \(\Delta\vc\), the clean flow trajectory, and local curvature bounds,
without evaluating the perturbed flow.
We separate the directional first-order response,
obtained by propagating \(\Delta\vc\) through the linearized clean flow, 
from the nonlinear remainder,
which captures higher-order effects of the finite displacement.
The resulting bound yields a probabilistic guarantee of clean-action retention.

\subsection{Perturbation Propagation and Distribution Shift}


Couple the clean and perturbed samplers through \textit{shared initial noise} \(\vz_0^{\prime} = \vz_0\):
\begin{equation}
    \vz_{k+1}
    =
    \psi_k(\vz_k \mid \vc),
    \qquad
    \vz_{k+1}^{\prime}
    =
    \psi_k(\vz_k^{\prime} \mid \vc^{\prime}).
    \label{eq:paired_flow_paths}
\end{equation}
Denote the step-\(k\) displacement as \(\boldsymbol{\delta}_k \coloneqq \vz_k^{\prime}-\vz_k\). 
A joint Taylor expansion about the clean state-context pair \((\vz_k,\vc)\) gives the exact recursion
\begin{equation}
    \boldsymbol{\delta}_{k+1}
    =
    \mJ_k^{z}\boldsymbol{\delta}_k
    +
    \mJ_k^{c}\Delta\vc
    +
    \ve_k
    \label{eq:exact_linear_residual_recursion}
\end{equation}
where 
\(\ve_k\) is the joint state-context nonlinear remainder. 
The term \(\mJ_k^{z}\boldsymbol{\delta}_k\) propagates accumulated displacement,
whereas \(\mJ_k^{c}\Delta\vc\) injects the context perturbation.
All Jacobians are evaluated along the clean trajectory.
For $j<k$, define the chronological transition operator
\begin{equation}
    \mT_{k,j}
    =
    \mJ_{k-1}^{z}
    \mJ_{k-2}^{z}
    \cdots
    \mJ_j^{z},
    \qquad
    \mT_{j,j}
    =
    \mI.
    \label{eq:chronological_product}
\end{equation}
Repeated substitution of \eqref{eq:exact_linear_residual_recursion},
together with \(\boldsymbol{\delta}_0 = 0\), yields
\begin{equation}
    \boldsymbol{\delta}_k
    =
    \sum_{\ell=0}^{k-1}
    \mT_{k,\ell+1}
    \mJ_\ell^{c}\Delta\vc
    +
    \sum_{\ell=0}^{k-1}
    \mT_{k,\ell+1}
    \ve_\ell,
    \label{eq:delta_unrolled}
\end{equation}
which exactly decomposes the step-\(k\) displacement into the directional first-order response to \(\Delta\vc\) and the nonlinear remainder,
both propagated through the clean-trajectory Jacobians.




\textbf{From pointwise displacement to distribution shift.}
The random initial noise \(\vz_0\) induces distributions \(P_k\) and \(Q_k\) over the clean and perturbed states \(\vz_k\) and \(\vz_k^{\prime}\), respectively.
Trajectories sharing the same initial noise defines a coupling of these distributions, and yields
\begin{align}
    W_2(P_k,Q_k)
    &=
    \inf_{\gamma\in\Pi(P_k,Q_k)}
    \left(
        \E_{(\vz,\vz^{\prime})\sim\gamma}
        \left[
            \|\vz^{\prime}-\vz\|_2^2
        \right]
    \right)^{1/2}  
    \le
    \left(
        \E_{\vz_0}
        \left[
            \|\boldsymbol{\delta}_k\|_2^2
        \right]
    \right)^{1/2}.
    \label{eq:w2_definition}
\end{align}
Substituting the exact decomposition in (\ref{eq:delta_unrolled}) and applying the triangle inequality gives
\begin{equation}
    W_2(P_k,Q_k)
    \le \Biggl(\E\Biggl[
        \biggl\|\sum_{\ell=0}^{k-1}\mT_{k,\ell+1}\mJ_\ell^c\Delta\vc\biggr\|_2^2
    \Biggr]\Biggr)^{1/2}
    +\Biggl(\E\Biggl[
        \biggl\|\sum_{\ell=0}^{k-1}\mT_{k,\ell+1}\ve_\ell\biggr\|_2^2
    \Biggr]\Biggr)^{1/2}.
    \label{eq:w2_first_order_with_error}
\end{equation}
All quantities on the right-hand side of (\ref{eq:w2_first_order_with_error}) are determined by the clean-trajectory Jacobians and the measured \(\Delta\vc\) except for \(\ve_\ell\), which depends on the perturbed states.
We next bound these unknown terms through local curvature, without evaluating the perturbed flow.

\subsection{Bounding the Nonlinear Remainder}
\label{sec:bounding_nonlinear_terms}

The nonlinear remainder in (\ref{eq:w2_first_order_with_error}) depends on the unknown perturbed states.
To bound it without evaluating the perturbed flow,
we require a reference displacement determined entirely by the clean trajectory and \(\Delta\vc\).
We therefore define the first-order displacement prediction
\begin{equation}
    \hat{\boldsymbol{\delta}}_{k}
    =
    \sum_{\ell=0}^{k-1}
    \mT_{k,\ell+1}
    \mJ_\ell^{c}\Delta\vc,
    \qquad 
    \hat{\boldsymbol{\delta}}_0=\mathbf{0}.
    \label{eq:predicted_state_displacement}
\end{equation}
This displacement decomposition identifies the prediction error with the accumulated nonlinear remainder,
\(
    \boldsymbol{\delta}_k-\hat{\boldsymbol{\delta}}_k=\sum_{\ell=0}^{k-1}\mT_{k,\ell+1}\ve_\ell,
\)
whose \(L^2\) norm is the unresolved term in (\ref{eq:w2_first_order_with_error}).

To control this contribution, 
we bound each local remainder \(\ve_\ell\) using the velocity field's joint state-context Hessian over tubes around the first-order perturbation segments.
We first define a radius-dependent curvature bound,
then recursively construct tubes containing the true Taylor segments.

\textbf{Recursive curvature bound.}
For a candidate radius \(r \geq 0\), consider the tube formed by segments from the clean pair \((\vz_k, \vc)\) to a candidate endpoint \((\vz_k + \vd, \vc + \Delta\vc)\), 
where \(\|\vd - \hat{\boldsymbol{\delta}}_{k}\|_F \leq r\).
Define 
\begin{equation}
    \overline {\mathcal{M}}_k(r)
    \coloneqq
    \sup_{\substack{
        s\in[0,1],\  \\ 
        \|\vd-\hat{\boldsymbol{\delta}}_k\|_F\le r
    }}
    \left\|
        \nabla^2 u_{t_k}^{\theta}
        (\vz_k+s\vd \mid \vc + s\Delta\vc)
        [(\vd,\Delta\vc), (\vd,\Delta\vc)]
    \right\|_F,
    \label{eq:flow_tube_curvature}
\end{equation}

Thus, \(\overline{\mathcal{M}}_k\) bounds the curvature over an explicitly specified region, without reference to an unknown perturbed state. Starting from $r_0=0$, we have:
\begin{equation}
    r_{k+1}
    =
    \|\mJ_k^z\|_{\mathrm{op}}r_k
    +
    \frac{h}{2}\overline{\mathcal{M}}_k(r_k), \qquad 
    k = 0, \dots, N-1.
    \label{eq:state_displacement_bound}
\end{equation}
Set \(\overline{M}_k = \overline{\mathcal{M}}_k(r_k)\).
We now show that these radii certify \(\|\boldsymbol{\delta}_k-\hat{\boldsymbol{\delta}}_k\|_F \le r_k\).
The claim holds initially because \(\delta_0 = \hat{\delta}_0 = 0\). If it holds at step \(k\), the true displacement \(\delta_k\) is admissible in \(M_k\). The integral Taylor remainder therefore gives $\|\ve_k\|_F\le h\overline M_k/2$, and
\begin{equation}
    \|\delta_{k+1}-\hat{\delta}_{k+1}\|_F
    =\|J_k^z(\delta_k-\hat{\delta}_k)+\ve_k\|_F
    \le \|J_k^z\|_{\mathrm{op}}r_k+\tfrac h2\overline M_k=r_{k+1}.
\end{equation}
Thus, induction establishes containment at every flow step, as
illustrated by the green tube in Figure~\ref{fig:teaser}.

\begin{theorem}[Wasserstein-2 bound with tube curvature]
\label{thm:w2_directional_curvature}
Suppose the velocity fields are twice continuously differentiable on neighborhoods of the tubes defined above, with finite $\overline M_\ell$ for every $\ell<N$ almost surely. Assume that the clean and perturbed state distributions have finite second moments. For every $k\le N$,
\begin{equation}
    W_2(P_k,Q_k)
    \le \bigl(\E[\|\hat{\boldsymbol{\delta}}_k\|_F^2]\bigr)^{1/2}
    +\frac h2\Biggl(\E\Biggl[
        \biggl(\sum_{\ell=0}^{k-1}
            \|\mT_{k,\ell+1}\|_{\mathrm{op}}\overline M_\ell
        \biggr)^2
    \Biggr]\Biggr)^{1/2}.
    \label{eq:w2_directional_curvature_bound}
\end{equation}
The expectation is over the shared initial noise $\vz_0$, on which the clean trajectory, predictions, radii, and curvature quantities depend. A proof is given in Appendix~\ref{sec:proof_1}.
\end{theorem}


\subsection{From Bounded Distribution Shift to Probability Mass within a Region}
\label{sec:probabilistic_bound}

Let $P$ and $Q$ denote the clean and perturbed \textit{executed-action} distributions, respectively (the laws of $Sz_N$ and $Sz_N^\prime$). For executed actions, Theorem~\ref{thm:w2_directional_curvature} applies with $\hat{\boldsymbol{\delta}}_N$ replaced by $S\hat{\boldsymbol{\delta}}_N$ and $\mT_{N,\ell+1}$ replaced by $S\mT_{N,\ell+1}$ in the terminal bound. The full-state tube construction remains unchanged. Denote the resulting bound by $B$, so that
\begin{equation}
    W_2(P,Q)\le B.
    \label{eq:w2_final_bound}
\end{equation}
Since $W_2^2$ is the minimum expected squared transport cost between two distributions, $B^2$ gives a transport budget for the perturbation. We use this budget to control the probability that perturbed actions remain within a prescribed clean-action region.

\textbf{Clean-action region.}
For a measurable scalar score $f:\mathbb{R}^n\rightarrow\mathbb{R}\cup\{+\infty\}$ and threshold $\tau\in\mathbb{R}$, define
\begin{equation}
    A_\tau \coloneqq \{\va\in\mathbb{R}^n:f(\va)\le\tau\}.
\end{equation}
In our work, we consider $f$ as the negative log of a density estimate fitted to clean action projections onto a fixed subspace. Our experiments use density estimates of clean principal-component scores, so retention measures typicality under the chosen projected score.

For any action $\va\in\mathbb{R}^n$, define its distance to the complement of the region,
\begin{equation}
    d(\va)
    =
    d(\va,A_\tau^c)
    =
    \inf_{\tilde{\va}\notin A_\tau}
    \|\va-\tilde{\va}\|_2.
    \label{eq:action_margin}
\end{equation}
Thus $d(\va)=0$ whenever $\va\notin A_\tau$. For $\va\in A_\tau$, transporting $\va$ outside the region incurs squared cost at least $d(\va)^2$. Consequently, these margins, together with the transport budget $B^2$, yield the following retention guarantee.

\begin{theorem}[Worst-case probability bound under $W_2$ budget]
\label{thm:probabilistic_w2_bound}
If $W_2(P,Q)\le B$, then
\begin{equation}
    Q(A_\tau)
    \ge
    \sup_{\lambda\ge0}
    \left\{
        \E_{\va\sim P}
        \left[
            \min\left\{
                1,
                \lambda d(\va)^2
            \right\}
        \right]
        -
        \lambda B^2
    \right\}.
    \label{eq:probabilistic_w2_bound}
\end{equation}
\end{theorem}

This bound is standard and follows from the worst-case probability reformulation of \citet{blanchet2017quantifyingdistributionalmodelrisk}, specialized to the type-2 Wasserstein distance. It converts the shift budget and clean-action margins into a lower bound on perturbed-policy coverage.

\textbf{Accounting for systematic translation.}
The scalar budget $B^2$ bounds transport cost but does not specify the directions in which mass moves. Theorem~\ref{thm:probabilistic_w2_bound} therefore allows transport in the directions that most efficiently reduce coverage of $A_\tau$. This can be conservative when the displacement contains a predictable translation component. We account for this component using the predicted mean executed-action shift,
\begin{equation}
    m
    \coloneqq
    \E_{\vz_0}
    \left[
        S\hat{\boldsymbol{\delta}}_N
    \right]
    =
    \E_{\vz_0}
    \left[
        \sum_{\ell=0}^{N-1}
        S\mT_{N,\ell+1}\mJ_\ell^c\Delta\vc
    \right].
    \label{eq:predicted_action_translation}
\end{equation}
This is the mean first-order prediction, rather than the exact mean action shift. Let $Q'=Q-m$ denote the distribution obtained by subtracting $m$ from each perturbed action. The shared-noise coupling and the same remainder bound give $W_2(P,Q')\le b$, where
\begin{equation}
    b
    =
    \bigl(
        \E_{\vz_0}[
            \|S\hat{\boldsymbol{\delta}}_N-m\|_F^2
        ]
    \bigr)^{1/2}
    +
    \frac h2
    \Biggl(
        \E_{\vz_0}
        \Biggl[
            \biggl(
                \sum_{\ell=0}^{N-1}
                \|S\mT_{N,\ell+1}\|_{\mathrm{op}}
                \overline M_\ell
            \biggr)^2
        \Biggr]
    \Biggr)^{1/2}.
    \label{eq:predicted_translation_residual_budget}
\end{equation}
The first term captures variation of the predicted executed-action displacement around its mean, while the second bounds the accumulated nonlinear remainder. Thus $b$ bounds the residual distributional discrepancy after subtracting $m$. We apply the probability bound to this residual budget while retaining the translation in the region geometry.

\begin{corollary}[Probability bound after translation]
\label{crl:probabilistic_w2_bound_translation}
Let $P$ and $Q$ be distributions on $\mathbb{R}^n$ with finite second moments, and let $A_\tau$ be a measurable region. For a specified translation $m\in\mathbb{R}^n$, let $Q'=Q-m$ denote the distribution obtained by subtracting $m$ from each sample drawn from $Q$. If, for some $b\ge0$,
\begin{equation}
    W_2(P,Q')\le b,
    \label{eq:translation_residual_budget}
\end{equation}
then
\begin{equation}
    Q(A_\tau)
    \ge
    \sup_{\lambda\ge0}
    \left\{
        \E_{\va\sim P}
        \left[
            \min\left\{
                1,
                \lambda d(\va+m)^2
            \right\}
        \right]
        -
        \lambda b^2
    \right\}.
    \label{eq:probabilistic_w2_bound_translation}
\end{equation}
A proof is given in Appendix~\ref{sec:crl_proof}.
\end{corollary}
\section{Experiments}
\label{sec:experiments}

Our experiments address three questions: 
(1) How does perturbation direction affect action-distribution shifts at matched context magnitudes? (2) How closely does the numerical estimate of our direction-dependent bound track these shifts, and how does it compare with oracle and worst-direction curvature calculations? (3) What do the resulting probabilistic lower bounds tell us about how likely perturbed actions will stay within a region typical of the clean policy?

\begin{figure}[h!]
    \centering
    \includegraphics[width=0.9\linewidth]{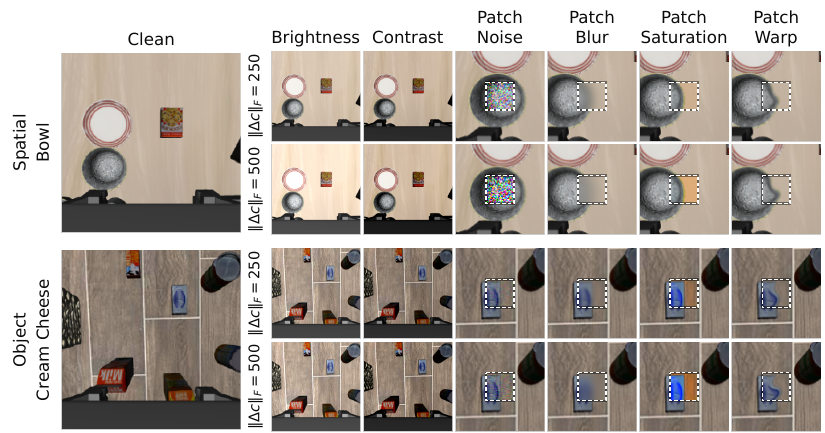}
    \caption{
    Visual perturbations on the LIBERO dataset at context-displacement magnitudes of $\|\Delta\vc\|_F = 250$ and $500$. The tasks are: ``pick up the black bowl between the plate and the ramekin and place it on the plate'' (top) and ``pick up the cream cheese and place it in the basket'' (bottom).
    }
    \label{fig:perturbations}
\end{figure}

\paragraph{Model, observations, and visual perturbations.}
We analyze a $\pi_{0.5}$ policy finetuned on the LIBERO dataset \citep{liu2023liberobenchmarkingknowledgetransfer}. The main experiments use observations from two LIBERO tasks shown in Figure \ref{fig:perturbations}.
Fixing the observation allows us to examine the effects of perturbation direction and magnitude on the action distribution. The observation contains language, robot proprioception and isometric and wrist-view images, preprocessed to $224\times224$ with pixel values in $[-1,1]$. We perturb the wrist-view image while holding the isometric view fixed and evaluate the VLM on the clean and perturbed observations to measure $\Delta\vc$. All reported action distances use the selected executed-action chunk in normalized policy coordinates, with the Frobenius norm.

We construct six perturbation families: brightness, contrast, patch noise, patch blur, patch saturation, and patch warping. For each perturbation family, we vary its transformation strength and calibrate it to approximately achieve the target measured context-displacement magnitude $\|\Delta c\|_F$. Brightness and contrast affect the full wrist-camera image, while noise, blur, saturation, and warp affect a local patch. The other camera view remains unchanged. Figure~\ref{fig:perturbations} illustrates the resulting image changes at selected magnitudes of change in context.

\vspace{-10.0pt}
\paragraph{Empirical comparison of the derived Wasserstein-2 bound.}

We evaluate how closely the numerical estimate of Theorem~\ref{thm:w2_directional_curvature} tracks executed-action distribution shifts. The calculation uses the measured context change, clean flow trajectories, and curvature evaluations within the numerically constructed tubes and does not require knowledge of perturbed flow trajectories. We then compare our method in an ablation study with an oracle curvature calculation that uses the actual displacement direction and less informed curvature calculations. This ablation uses a separate suite of global brightness, pixel-noise, contrast, zoom, Gaussian-blur, and saturation perturbations applied to both cameras, whereas the main study perturbs only one camera. Numerical curvature procedures are described in Section ~\ref{sec:numerical_curvature} of the Appendix.

For evaluation, we run clean and perturbed samplers using shared Gaussian initial-noise draws. We compute the root mean square between paired executed-action samples and compute Wasserstein-2 distance between the empirical action distributions by optimal assignment.

We plot these quantities against $\|\Delta\vc\|_F$ for each perturbation family. Comparisons at matched context magnitudes reveal directional differences in action sensitivity, while comparisons between our theoretical bound, paired RMS, and empirical Wasserstein-2 distance assess the accuracy of the bound and the cost of the shared-noise coupling.

\paragraph{Probabilistic Action Retention.}

We evaluate the probability bound of Section~\ref{sec:probabilistic_bound} using a region $A_\tau=\{\va:f(\va)\le \tau\}$ constructed from clean action samples. We hold this region fixed under visual perturbations, so $Q(A_\tau)$ measures how often the perturbed policy generates actions within the selected clean-action region.

Using evaluation samples, we estimate the clean and perturbed coverage by $\widehat P(A_\tau)=M^{-1}\sum_{i=1}^{M}\mathbbm{1}\{\va_i\in A_\tau\}$ and $\widehat Q(A_\tau)=M^{-1}\sum_{i=1}^{M}\mathbbm{1}\{\va_i'\in A_\tau\}$, respectively. For the translation-adjusted calculation in Corollary~\ref{crl:probabilistic_w2_bound_translation}, we replace $d_i$ by $d(\va_i+\widehat m,A_\tau^c)$ and $B$ by the estimated residual budget $\widehat b$ from Equation \ref{eq:predicted_translation_residual_budget}. We compare these estimates with clean and perturbed coverage across perturbation families and magnitudes. Because both the budgets and expectations are estimated numerically, the reported values are estimates of the theoretical probability bounds.
\section{Results and Analysis}
\label{sec:results_and_analysis}
\begin{wrapfigure}{r}{0.64\textwidth}
    \centering
    \vspace{-1.2em}
    
    \includegraphics[width=\linewidth]
        {{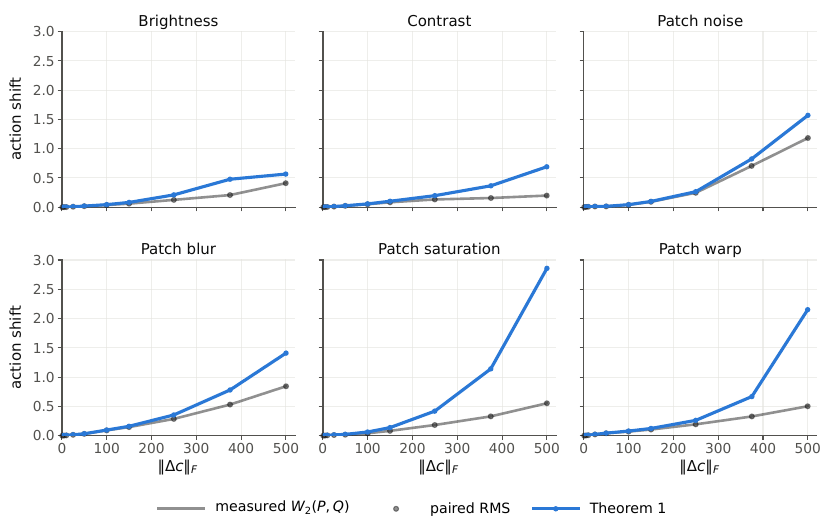}}
    
    \caption{
        \textbf{Numerical Wasserstein-2 bound.}
            Empirical action-distribution shifts
            and Theorem~\ref{thm:w2_directional_curvature} across perturbation magnitudes for the black bowl pick and place task.
    }
    \label{fig:perturbation_scaling}
    \vspace{-0.8em}
\end{wrapfigure}

\paragraph{Wasserstein-2 Bound on Perturbed Action Chunks.} 
Table~\ref{tab:bound_1_table} shows that the numerical estimate of Theorem~\ref{thm:w2_directional_curvature} closely tracks the empirical Wasserstein-2 distance at small context displacements. At $\|\Delta c\|_F=100$, the estimates are within a factor of approximately $1.8$ of the empirical distances across all six perturbation families and both observations. Figure~\ref{fig:perturbation_scaling} further illustrates this agreement and the increasing conservatism at larger displacements.

Table~\ref{tab:bound_1_table} also shows that context-displacement magnitude alone does not determine the action-distribution shift. For the black-bowl observation at $\|\Delta c\|_F=500$, patch noise produces an empirical Wasserstein-2 distance of $1.2$, compared with $0.20$ for contrast. This ordering reverses for the cream-cheese observation, where contrast produces a larger shift than patch noise. These comparisons highlight the importance of accounting for perturbation direction in the robustness bound.

As context displacement increases, larger tubes may be needed to control the nonlinear remainder. These tubes admit a broader range of state displacements over which curvature is bounded, and the resulting remainder estimates are amplified through subsequent flow steps. This can make the estimates increasingly conservative, even when the observed action shift remains small. The results support the construction's usefulness in the local regime while showing that its numerical estimates can become uninformative at larger displacements.

\paragraph{Numerical Curvature Ablation Study.} 

\begin{wrapfigure}{r}{0.64\textwidth}
    \centering
    \vspace{-1.2em}
    
        \includegraphics[width=\linewidth]{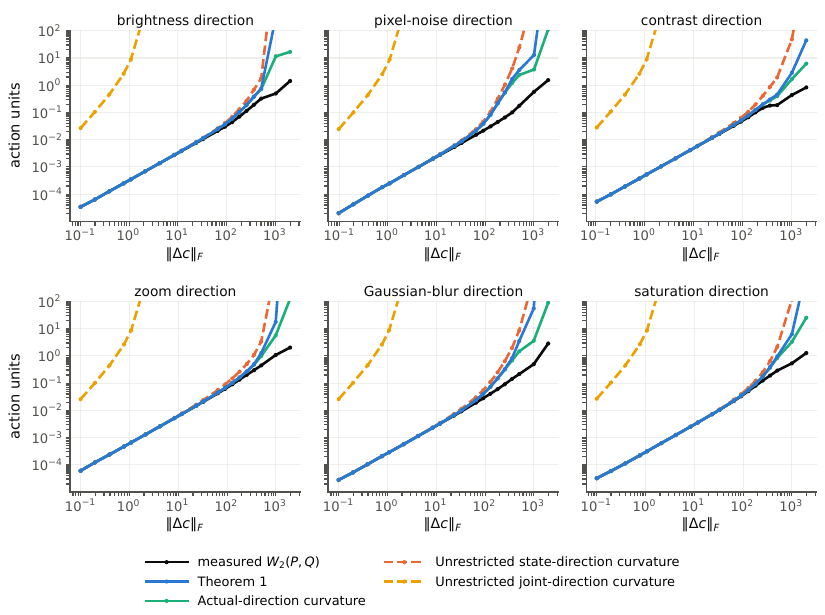}
        \caption{
            \textbf{Curvature Ablation.} Numerical approximation of the Wasserstein-2 bound from Theorem~\ref{thm:w2_directional_curvature} and comparison
            with alternative curvature calculations.
        }
        \label{fig:curvature_ablation}
\end{wrapfigure}

Figure~\ref{fig:curvature_ablation} compares curvature estimates that retain different amounts of directional information. All curvature variants are compared under the same ablation protocol, detailed in Appendix \ref{sec:numerical_curvature}. 

Our tube-based estimate (Theorem~\ref{thm:w2_directional_curvature}) closely tracks the empirical Wasserstein-2 shift and the oracle estimate (green) using the true displacement at small context displacements, without requiring perturbed flow trajectories. Even with the true displacement direction, the oracle bounds the magnitude of the nonlinear remainder and its propagation, so its estimate can remain conservative relative to the empirical shift. The closeness of our estimate to the oracle suggests that controlling the unknown displacement through the tube adds little conservatism in the local regime.   

In contrast, allowing arbitrary state or joint state-context directions yields substantially looser estimates that grow more rapidly with perturbation magnitude. The unrestricted joint-direction calculation searches over both context and flow-state directions and uses the largest curvature value found by the iterative search. This comparison highlights the benefit of preserving the measured context direction and controlling state-displacement uncertainty around the first-order prediction.

\begin{table*}[ht!]
    \centering
    \caption{
        Comparison of the empirical Wasserstein-2 ($W_2$) estimate with our Theorem \ref{thm:w2_directional_curvature} bound under perturbation magnitudes $\|\Delta c\|_F = \{100, 250, 500\}$ on two separate tasks at a fixed observation.
    }
    \vspace{10.0pt}

    \label{tab:bound_1_table}

    \small
    \setlength{\tabcolsep}{2.5pt}
    \renewcommand{\arraystretch}{1.00}
    \resizebox{0.99\textwidth}{!}{%
        \begin{tabular}{l cc cc cc cc cc cc}
\toprule
&
\multicolumn{6}{c}{\textbf{LIBERO Spatial: Black Bowl}}
&
\multicolumn{6}{c}{\textbf{LIBERO Object: Cream Cheese}}
\\
\cmidrule(lr){2-7}
\cmidrule(lr){8-13}

&
\multicolumn{2}{c}{$\|\Delta c\|_F = 100$}
&
\multicolumn{2}{c}{$250$}
&
\multicolumn{2}{c}{$500$}
&
\multicolumn{2}{c}{$100$}
&
\multicolumn{2}{c}{$250$}
&
\multicolumn{2}{c}{$500$}
\\
\cmidrule(lr){2-3}
\cmidrule(lr){4-5}
\cmidrule(lr){6-7}
\cmidrule(lr){8-9}
\cmidrule(lr){10-11}
\cmidrule(lr){12-13}

\textbf{Perturbation}
& $W_2$ & \textbf{Thm. 1}
& $W_2$ & \textbf{Thm. 1}
& $W_2$ & \textbf{Thm. 1}
& $W_2$ & \textbf{Thm. 1}
& $W_2$ & \textbf{Thm. 1}
& $W_2$ & \textbf{Thm. 1}
\\
\midrule

Brightness
& 0.038 & \textbf{0.045}
& 0.13 & \textbf{0.21}
& 0.41 & \textbf{0.57}
& 0.081 & \textbf{0.11}
& 0.050 & \textbf{0.063}
& 0.42 & \textbf{1.6}
\\

Contrast
& 0.051 & \textbf{0.058}
& 0.13 & \textbf{0.20}
& 0.20 & \textbf{0.69}
& 0.12 & \textbf{0.17}
& 0.29 & \textbf{0.88}
& 0.54 & \textbf{6.0}
\\

Patch noise
& 0.041 & \textbf{0.044}
& 0.25 & \textbf{0.27}
& 1.2 & \textbf{1.6}
& 0.020 & \textbf{0.029}
& 0.076 & \textbf{0.16}
& 0.25 & \textbf{1.1}
\\

Patch blur
& 0.092 & \textbf{0.098}
& 0.29 & \textbf{0.35}
& 0.84 & \textbf{1.4}
& 0.023 & \textbf{0.029}
& 0.089 & \textbf{0.14}
& 0.35 & \textbf{0.94}
\\

Patch saturation
& 0.042 & \textbf{0.064}
& 0.18 & \textbf{0.42}
& 0.55 & \textbf{2.9}
& 0.074 & \textbf{0.090}
& 0.11 & \textbf{0.17}
& 0.12 & \textbf{79}
\\

Patch warp
& 0.071 & \textbf{0.080}
& 0.19 & \textbf{0.26}
& 0.50 & \textbf{2.2}
& 0.028 & \textbf{0.050}
& 0.070 & \textbf{9.5}
& 0.18 & \textbf{120}
\\

\bottomrule
\end{tabular}

    }
\end{table*}

Theorem \ref{thm:w2_directional_curvature} establishes a rigorous upper bound under its stated assumptions. In practice, we approximate operator norms using power iteration and curvature constants using finite numerical searches. Appendix~\ref{sec:numerical-convergence} examines the accuracy and computational cost of these approximations, supporting the numerical budgets chosen in this paper over the tested conditions. Appendix~\ref{sec:numerical-tube-containment} further checks whether the resulting numerical tubes contain the actual perturbed trajectories, and Appendix~\ref{sec:first-order-contributions} separately examines the contribution of nonlinear remainder control beyond the first-order prediction.

To examine applicability across datasets, we extend the analysis to an observation from DROID \citep{khazatsky2025droidlargescaleinthewildrobot}, a dataset collected with real robots, using a DROID-finetuned $\pi_{0.5}$ checkpoint (Appendix~\ref{sec:droid-towel}). This additional evaluation demonstrates that our theoretical bound can remain informative on real-robot imagery beyond the simulated LIBERO observations.

\begin{figure*}[h!]
    \centering
    \includegraphics[width=0.95\textwidth]{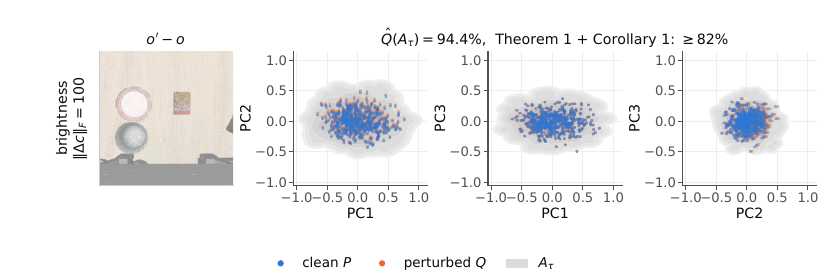}
    \caption{
        \textbf{Probabilistic Action Retention.} Clean and perturbed action samples projected onto the first three principal components under a brightness perturbation. $A_{0.95}$ denotes a region containing approximately $95\%$ of clean actions. Observed perturbed coverage is $94.4\%$, while our Wasserstein-2 bound together with Corollary~\ref{crl:probabilistic_w2_bound_translation} yields a lower-bound estimate of $82\%$.
    }
    \label{fig:level_set}
\end{figure*}

\paragraph{Probabilistic Action Retention.} Beyond quantifying distribution shift, our Wasserstein-2 bound can be used to lower-bound the probability that perturbed actions remain within a region typical of the clean policy. Figure~\ref{fig:level_set} illustrates this for a small brightness perturbation. We define $A_{0.95}$ as a clean-action region containing approximately $95\%$ of clean samples. The perturbed policy retains $94.4\%$ of its samples within this region, while Corollary \ref{crl:probabilistic_w2_bound_translation} together with our distribution-shift bound yields a numerical lower-bound estimate of $82\%$. This provides one example of how a known perturbation direction can yield an informative numerical estimate of clean-action retention under a new visual condition. Appendix \ref{sec:numerical_prob_bound} shows that translation adjustment gives tighter retention estimates, even when the unadjusted estimates fall to zero.

\section{Conclusion and Future Work}
\label{sec:conclusion}

We study how a specified visual perturbation changes the action distribution of a flow-matching VLA at fixed observations. Our analysis illustrates why perturbation direction matters in the high-dimensional conditioning space. Context changes of similar magnitude can produce substantially different action shifts, while bounds uniform over a context ball must also account for sensitive directions that may not arise from the specified visual change. Given the measured context change, our direction-dependent Wasserstein-2 bound provides a way to analyze this response without requiring perturbed flow trajectories.

This distributional perspective opens new possibilities for understanding VLA robustness. We explore one application by using a standard probability bound to estimate how likely the perturbed policy is to produce actions typical of the clean observation. Our experiments illustrate the potential of this approach for small perturbations, while highlighting the need for tighter numerical control of nonlinear effects at larger magnitudes. Extending action-level bounds across successive observations and connecting them to closed-loop task success are promising directions for future work.

\clearpage

\subsection*{AI use statement}

In this work, we used generative AI tools for aiding and polishing writing, debugging code, and providing feedback on research  methodology and mathematical claims.
We have not used generative AI tools for generating synthetic datasets, help developing theoretical models or conceptual frameworks, providing critical ingredients for proving mathematical claims, assisting in the writing of proofs, implementing methods, supporting qualitative and thematic data analysis, interpreting results. AI assisting with translation, cleaning and reformatting datasets are not applicable to this work. We have reviewed all AI-assisted work. We take responsibility for the final content of this work,
including text, claims or artifacts produced with the aid of generative AI.

\subsection*{Reproducibility statement}

We used a pretrained $\pi_{0.5}$ model in this work finetuned on the LIBERO dataset. Weights for this model are publicly available at \url{https://huggingface.co/lerobot/pi05_libero_finetuned_v044}.

The main text identifies the evaluated tasks, and the appendix describes the numerical curvature calculations and probability estimates. Tabulated numerical results are provided in Appendix~\ref{sec:tabular_data}.

\bibliography{iclr2027_conference}
\bibliographystyle{iclr2027_conference}

\appendix
\section{Appendix}

\subsection{Proofs}

\subsubsection{Proof of the Wasserstein-2 Bound with Tube Curvature}
\label{sec:proof_1}

\begin{proof}
Fix a shared initial noise $\vz_0$ and consider the clean and perturbed trajectories with contexts $\vc$ and $\vc+\Delta\vc$. Their displacement is $\boldsymbol{\delta}_k=\vz_k'-\vz_k$. We first establish that the true displacement remains within the tube around its first-order prediction.

Recall that $\psi_k(\vz\mid\vc)=\vz+h\,u_{t_k}^{\theta}(\vz\mid\vc)$.
The identity term is linear, so the nonlinear residual arises entirely from the velocity field. Writing $\vx_k=(\vz_k,\vc)$ and $\Delta\vx_k=(\boldsymbol{\delta}_k,\Delta\vc)$, the exact integral remainder gives
\begin{equation}
    \ve_k
    =
    h\int_0^1
        (1-s)
        \nabla^2u_{t_k}^{\theta}
        (\vx_k+s\Delta\vx_k)
        [\Delta\vx_k,\Delta\vx_k]
    \,ds.
    \label{eq:exact_tube_residual}
\end{equation}

At initialization, $\boldsymbol{\delta}_0=\hat{\boldsymbol{\delta}}_0=\mathbf{0}$ and $r_0=0$, so the prediction-error bound holds. Suppose that $\|\boldsymbol{\delta}_k-\hat{\boldsymbol{\delta}}_k\|_F\le r_k$. Then $\vd=\boldsymbol{\delta}_k$ is an admissible displacement in the supremum defining $\overline M_k$. The entire true interpolation segment therefore lies in the tube, and Equation~\ref{eq:exact_tube_residual} yields
\begin{equation}
    \|\ve_k\|_F
    \le h\int_0^1(1-s)
        \bigl\|\nabla^2u_{t_k}^{\theta}(\vx_k+s\Delta\vx_k)
        [\Delta\vx_k,\Delta\vx_k]\bigr\|_F\,ds
    \le h\overline M_k\int_0^1(1-s)\,ds
    =\tfrac h2\overline M_k.
    \label{eq:one_step_residual_bound}
\end{equation}

Subtracting the first-order prediction recursion from
the exact displacement recursion gives
\begin{equation}
    \boldsymbol{\delta}_{k+1}
    -
    \hat{\boldsymbol{\delta}}_{k+1}
    =
    \mJ_k^z
    \left(
        \boldsymbol{\delta}_k-\hat{\boldsymbol{\delta}}_k
    \right)
    +
    \ve_k.
\end{equation}
Consequently,
\begin{equation}
    \|\boldsymbol{\delta}_{k+1}-\hat{\boldsymbol{\delta}}_{k+1}\|_F
    \le \|\mJ_k^z\|_{\mathrm{op}}
        \|\boldsymbol{\delta}_k-\hat{\boldsymbol{\delta}}_k\|_F+\|\ve_k\|_F
    \le \|\mJ_k^z\|_{\mathrm{op}}r_k+\tfrac h2\overline M_k=r_{k+1}.
    \label{eq:state_envelope_induction}
\end{equation}
By induction, the prediction-error bound holds for every $k\le N$, and $\|\ve_k\|_F\le h\overline M_k/2$ for every $k<N$. Each radius $r_k$ depends only on preceding steps, so this argument does not require knowledge of the perturbed trajectory to construct the tube.

Unrolling the prediction and error recursions gives
\begin{equation}
    \hat{\boldsymbol{\delta}}_k
    =
    \sum_{\ell=0}^{k-1}
        \mT_{k,\ell+1}\mJ_\ell^c\Delta\vc,
    \qquad
    \boldsymbol{\delta}_k-\hat{\boldsymbol{\delta}}_k
    =
    \sum_{\ell=0}^{k-1}
        \mT_{k,\ell+1}\ve_\ell.
\end{equation}
Thus,
\begin{equation}
    \|\boldsymbol{\delta}_k-\hat{\boldsymbol{\delta}}_k\|_F
    \le
    \frac{h}{2}
    \sum_{\ell=0}^{k-1}
        \|\mT_{k,\ell+1}\|_{\mathrm{op}}
        \overline M_\ell.
    \label{eq:accumulated_tube_residual}
\end{equation}

The shared initial noise defines a coupling of $P_k$ and $Q_k$. Using this coupling and the triangle inequality in $L^2$,
\begin{equation}
    W_2(P_k,Q_k)
    \le \bigl(\E[\|\boldsymbol{\delta}_k\|_F^2]\bigr)^{1/2}
    \le \bigl(\E[\|\hat{\boldsymbol{\delta}}_k\|_F^2]\bigr)^{1/2}
    +\bigl(\E[\|\boldsymbol{\delta}_k-\hat{\boldsymbol{\delta}}_k\|_F^2]\bigr)^{1/2}.
\end{equation}
Substituting the expression for
$\hat{\boldsymbol{\delta}}_k$ and
Equation~\ref{eq:accumulated_tube_residual} proves
Equation~\ref{eq:w2_directional_curvature_bound}.

For executed actions, applying $S$ to the terminal displacement decomposition gives $S\boldsymbol{\delta}_N=S\hat{\boldsymbol{\delta}}_N+\sum_{\ell=0}^{N-1}S\mT_{N,\ell+1}\ve_\ell$. The same coupling and triangle-inequality argument therefore gives the executed-action bound using $S\hat{\boldsymbol{\delta}}_N$ and $\|S\mT_{N,\ell+1}\|_{\mathrm{op}}$.
\end{proof}

\subsubsection{Proof of Corollary \ref{crl:probabilistic_w2_bound_translation}}
\label{sec:crl_proof}

\begin{proof}
Apply Theorem~\ref{thm:probabilistic_w2_bound} to $P$ and $Q'$ with the region $A_\tau-m$. A sample drawn from $Q^\prime$ lies in $A_\tau-m$ exactly when the corresponding sample drawn from $Q$ lies in $A_\tau$. Thus $Q^\prime(A_\tau-m)=Q(A_\tau)$. The distance from $\va$ to leaving $A_\tau-m$ is $d(\va+m)$, giving the stated lower bound.
\end{proof}

\subsection{Details on Curvature Ablation Study}

The following section provides additional details on the curvature ablation, including specifications of the new perturbations considered, and how each curvature constant is calculated numerically. 

\begin{figure}[h!]
    \centering
    \includegraphics[width=0.8\linewidth]{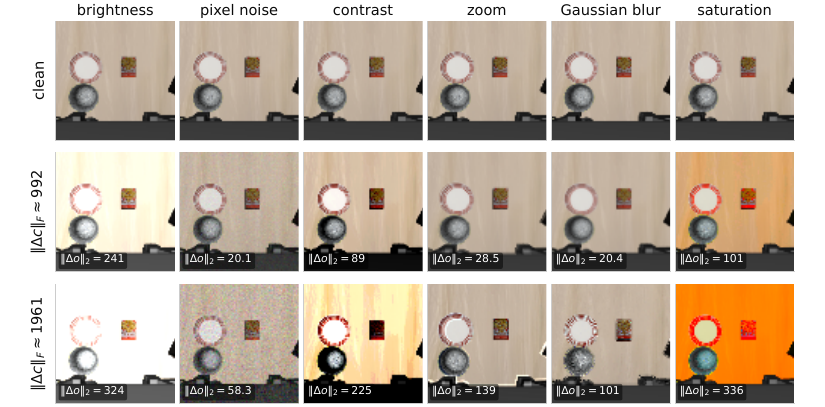}
    \caption{Image perturbations used for analysis for Libero-Spatial scene. Identical perturbations are also applied to the agent view camera. The same $\|\Delta c\|_F$ can be produced by vastly different ranges of image perturbations. Corresponding agent view visualizations of the same frame can be found in Figure \ref{fig:perturbations_agent}.}
    \label{fig:perturbations_wrist}
\end{figure}

\begin{figure}[h!]
    \centering
    \includegraphics[width=0.8\linewidth]{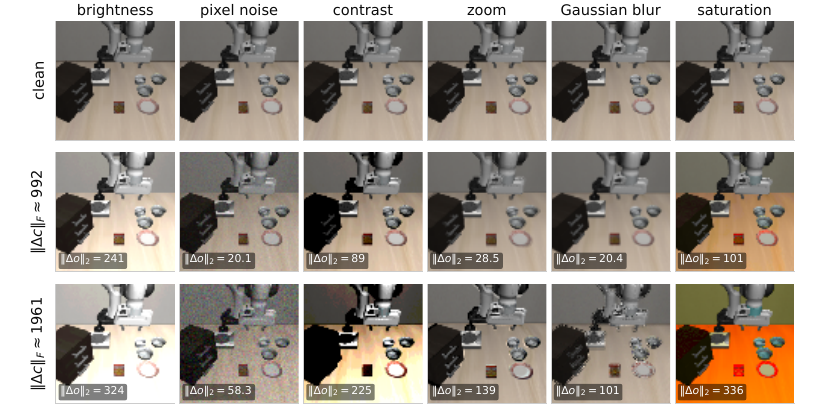}
    \caption{Ablation image perturbations used for analysis for the Libero-Spatial scene. The corresponding wrist-view perturbations are shown in Figure~\ref{fig:perturbations_wrist}. The same $\|\Delta c\|_F$ can be produced by vastly different ranges of image perturbations.}
    \label{fig:perturbations_agent}
\end{figure}

Figures \ref{fig:perturbations_wrist} and \ref{fig:perturbations_agent}  show the new classes of perturbations considered. Note that brightness and contrast are different global perturbations than the ones used in the main study because here they are applied to both agent view and wrist view images.

\subsubsection{Numerical Calculations of Curvature Constants}
\label{sec:numerical_curvature}

Figure \ref{fig:curvature_ablation} compares numerical curvature estimates that retain different amounts of perturbation-direction information. These comparisons examine how the choice of curvature calculation affects the estimated nonlinear remainder, with actual-direction curvature providing an oracle reference for the proposed tube construction. Below, we describe the numerical procedures used for each estimate. We use $N=10$ Euler steps, with a generated action chunk of shape $50\times32$. The executed-action selection $S$ retains the first 10 steps and 7 action coordinates. All calculations use float32 arithmetic. Below, $\vx_k=(\vz_k,\vc)$ and $\|(\vd,\Delta\vc)\|_{\mathrm{joint}}^2=\|\vd\|_F^2+\|\Delta\vc\|_F^2$. Hessian directional products are evaluated using automatic differentiation without forming the full Hessian.

\paragraph{Actual-direction curvature estimate.}
As an oracle comparison, we evaluate curvature along the actual joint displacement. For each shared initial-noise draw, we run the clean and perturbed samplers to obtain $\boldsymbol{\delta}_k=\vz_k'-\vz_k$ and define $\Delta\vx_k=(\boldsymbol{\delta}_k,\Delta\vc)$ and $\vv_k=\Delta\vx_k/\|\Delta\vx_k\|_{\mathrm{joint}}$.
For nonzero $\Delta\vx_k$, the corresponding directional curvature is
\begin{equation}
    M_{k,\vv_k}
    =
    \sup_{s\in[0,1]}
    \left\|
        \nabla^2u_{t_k}^{\theta}
        (\vx_k+s\Delta\vx_k)
        [\vv_k,\vv_k]
    \right\|_F.
\end{equation}
We approximate this supremum using $J=7$ equally spaced points,
$\mathcal S_{\mathrm{dir}}
=\{j/(J-1):j=0,\ldots,J-1\}$, giving
\begin{equation}
    \widehat M_{k,\vv_k}
    =
    \max_{s\in\mathcal S_{\mathrm{dir}}}
    \left\|
        \nabla^2u_{t_k}^{\theta}
        (\vx_k+s\Delta\vx_k)
        [\vv_k,\vv_k]
    \right\|_F.
    \label{eq:flow_directional_curvature_grid}
\end{equation}

The oracle calculation uses 16 shared initial-noise draws. Since $\vv_k$ is normalized, the magnitude-weighted curvature estimate used in the remainder calculation is
\begin{equation}
    \widehat{\overline M}_k^{\mathrm{oracle}}
    =
    \widehat M_{k,\vv_k}
    \|\Delta\vx_k\|_{\mathrm{joint}}^2.
\end{equation}
For $\Delta\vx_k=\mathbf{0}$, we set this quantity to zero.

\paragraph{Tube curvature estimate (Theorem 1).}

Our tube calculation uses the measured context change $\Delta\vc$ and the first-order predictions $\hat{\boldsymbol{\delta}}_k$ along the clean trajectory. It does not require the actual state displacements.

Let $\widehat r_k$ denote the numerically propagated prediction-error radius. For each interpolation point $s\in\mathcal S_{\mathrm{tube}}$, let $\mathcal D_{k,s}$ be a finite set of candidate state displacements satisfying $\|\vd-\hat{\boldsymbol{\delta}}_k\|_F\le\widehat r_k$. The main perturbation study and the curvature ablation use different numerical searches over these admissible displacements, as specified below. We estimate the tube curvature by
\begin{equation}
    \widehat{\overline M}_k
    =
    \max_{\substack{
        s\in\mathcal S_{\mathrm{tube}}\\
        \vd\in\mathcal D_{k,s}
    }}
    \left\|
        \nabla^2u_{t_k}^{\theta}
        \bigl(\vx_k+s(\vd,\Delta\vc)\bigr)
        [(\vd,\Delta\vc),(\vd,\Delta\vc)]
    \right\|_F.
    \label{eq:flow_tube_curvature_numerical}
\end{equation}

We use equally spaced interpolation grids $\mathcal S_{\mathrm{tube}}=\{j/(J-1):j=0,\ldots,J-1\}$. The main perturbation study uses $J=7$ for black bowl and $J=5$ for cream cheese. The curvature ablation uses $J=5$.

Starting from $\widehat r_0=0$, we propagate
\begin{equation}
    \widehat r_{k+1}
    =
    \widehat{\|\mJ_k^z\|}_{\mathrm{op}}
    \widehat r_k
    +
    \frac{h}{2}\widehat{\overline M}_k,
    \label{eq:numerical_tube_radius}
\end{equation}
where the operator norm is estimated by power iteration. The flow steps are processed sequentially for each initial-noise draw.

The finite candidate search can underestimate the curvature supremum, and finite power iteration does not certify an upper bound on the operator norm. Because these estimates enter the radius recursion, the numerical tubes need not contain the true displacements. We therefore report numerical estimates of the theoretical construction, rather than certified upper bounds.

\paragraph{Unrestricted state-direction curvature.}
This calculation retains the measured context displacement $\Delta\vc$ but discards the direction of the state displacement. We use $\|\hat{\boldsymbol{\delta}}_k\|_F+\widehat r_k$ as the numerical state-displacement envelope. Expanding the joint Hessian into context, mixed, and state contributions gives the following numerical curvature calculation, where the suprema are approximated by the searches described below:
\begin{align}
    \widehat{\overline M}_k^{\mathrm{state}}
    \approx{}&
    \max_{s\in\mathcal S_{\mathrm{dir}}}
    \left\|
        \nabla^2u_{t_k}^{\theta}
        (\vz_k\mid\vc+s\Delta\vc)
        [(\mathbf{0},\Delta\vc),(\mathbf{0},\Delta\vc)]
    \right\|_F
    \nonumber\\
    &+
    2\bigl(\|\hat{\boldsymbol{\delta}}_k\|_F+\widehat r_k\bigr)
    \sup_{\|\vd\|_F=1}
    \left\|
        \nabla^2u_{t_k}^{\theta}(\vx_k)
        [(\vd,\mathbf{0}),(\mathbf{0},\Delta\vc)]
    \right\|_F
    \nonumber\\
    &+
    \bigl(\|\hat{\boldsymbol{\delta}}_k\|_F+\widehat r_k\bigr)^2
    \sup_{\|\vd\|_F=1}
    \left\|
        \nabla^2u_{t_k}^{\theta}(\vx_k)
        [(\vd,\mathbf{0}),(\vd,\mathbf{0})]
    \right\|_F.
\end{align}

\paragraph{Unrestricted joint-direction curvature.}
This calculation also discards the measured context direction. We approximate the magnitude-weighted curvature by searching over unit joint state-context directions:
\begin{equation}
    \widehat{\overline M}_k^{\mathrm{joint}}
    \approx
    \left[
        \bigl(\|\hat{\boldsymbol{\delta}}_k\|_F+\widehat r_k\bigr)^2
        +
        \|\Delta\vc\|_F^2
    \right]
    \sup_{\|\vv\|_{\mathrm{joint}}=1}
    \left\|
        \nabla^2u_{t_k}^{\theta}(\vx_k)
        [\vv,\vv]
    \right\|_F.
\end{equation}
At each flow step, we retain the largest unit-direction curvature encountered across the search and 16 initial-noise draws, and take its maximum with the unit state-direction curvature estimate from the preceding calculation. The search is evaluated at clean state-context pairs and is not guaranteed to find the largest directional curvature. It therefore provides a numerical comparison with unrestricted directions, rather than a certified bound over the tubes. Its large values illustrate the conservatism of this particular calculation.

The first-order term is estimated using 128 initial-noise draws, whereas empirical Wasserstein-2 distances use optimal assignment between 512 clean and perturbed samples generated with shared noise. These different sample counts can produce small discrepancies between the numerical bound estimate and the empirical distance, particularly when the curvature contribution is extremely small.

\subsubsection{Numerical convergence and computational cost}
\label{sec:numerical-convergence}

The theory guarantees tube containment and the Wasserstein-2 upper bound under its assumptions. Numerical approximation can introduce errors in practice. Here we assess the paper's numerical budgets by comparing power iteration against exact SVD and testing larger direction and interpolation searches. These comparisons quantify numerical accuracy and computational cost.

The numerical radius recursion is
\[
\hat r_{k+1}
=
\hat a_k\hat r_k+\frac{h}{2}\widehat M_k,
\qquad \hat r_0=0.
\]
Here $\hat a_k$ estimates the amplification of an existing prediction error through one flow step, while $\widehat M_k$ estimates the curvature contribution that introduces additional nonlinear error. Power iteration approximates the former while the sampled directions and interpolation searches approximate the latter.

\paragraph{Power iteration.} For the one-step Jacobian $J_k=\partial z_{k+1}/\partial z_k$, we estimate $\hat a_k\approx\|J_k\|_{\mathrm{op}}$ using
\[
\hat a_k^{(r)}=\|J_kv^{(r)}\|_2,
\qquad
v^{(r+1)}
=
\frac{J_k^\top J_kv^{(r)}}
{\|J_k^\top J_kv^{(r)}\|_2}.
\]
The index $k$ denotes a flow step and $r$ a power iteration. Autograd computes the Jacobian-vector products. Power iteration searches for the direction of greatest amplification without constructing the full $1,600\times1,600$ Jacobian.

We compare the estimates with explicit Jacobian construction followed by SVD, using eight fixed initial-noise samples and all ten flow steps for each observation. Errors are median relative differences from the SVD reference over 80 Jacobians per frame. Times report the average cost for one initial-noise trajectory (ten flow steps) on an RTX 5090, averaged over both frames. We obtain this cost by dividing the measured total for eight trajectories by eight.

\begin{table}[htbp]
\centering
\caption{Power-iteration accuracy and computational cost.}
\vspace{5.0pt}
\label{tab:power-convergence}
\normalsize
\setlength{\tabcolsep}{4pt}
\begin{tabular}{rrrr}
\toprule
Power iterations &
\shortstack{Black Bowl\\error (\%)} &
\shortstack{Cream Cheese\\error (\%)} &
\shortstack{Time per\\trajectory (s)} \\
\midrule
1   & 5.57 & 9.74 & 0.14 \\
2   & 5.36 & 9.43 & 0.28 \\
5   & 4.00 & 5.92 & 0.70 \\
\textbf{10 (paper)} & \textbf{1.37} & \textbf{3.27} & \textbf{1.40} \\
30  & 0.48 & 0.46 & 4.19 \\
50  & 0.36 & 0.16 & 6.98 \\
100 & 0.03 & $<0.01$ & 14.0 \\
\midrule
Jacobian + SVD & 0 (reference) & 0 (reference) & 47.0 \\
\bottomrule
\end{tabular}
\end{table}

Ten iterations reduce the measured norm-estimation time by about $33\times$ relative to explicit Jacobian construction plus SVD, with median errors of 1.37\% and 3.27\% for the black bowl and cream cheese frames, respectively. Increasing to 100 iterations reduces these median errors to 0.03\% and below 0.01\%, while the maximum errors decrease from 16.44\% and 12.68\% to 2.26\% and 0.65\%. Thus, the paper's choice favors computational speed, while a larger budget provides higher numerical accuracy at approximately ten times the norm-estimation cost.

\paragraph{Curvature-search protocol.} We use the tube numerical search described in Appendix A.2.1. With $m$ displacement candidates, we search over $m-1$ directions. Along each direction, we evaluate curvature at $J$ equally spaced interpolation points and retain the largest value. The main study uses six directions and $J=7$ for black bowl, and four directions and $J=5$ for cream cheese, with direction seed 0.

To assess these two budgets separately, we use both observations and all six perturbation families at $\|\Delta c\|_F=100$, with eight fixed initial-noise samples. In both tables, the curvature and bound columns report the remaining percentage increase from a given budget to the largest tested budget:
\[
100\,\frac{q_{\mathrm{reference}}-q_{\mathrm{budget}}}{q_{\mathrm{budget}}},
\qquad q\in\{\widehat M_k,B\}.
\]
Smaller values indicate less change upon further refinement. The largest tested budget is the numerical reference, and its percentage-change entries are shown as dashes. Each budget is timed separately using seed 0. Times are averaged over the six perturbations for each frame and divided by eight to give the average cost per trajectory across ten flow steps. 

Table~\ref{tab:candidate-convergence} varies the direction count $m-1$ from 3 to 66. We retain the paper's interpolation grids and repeat the comparison with direction seeds 0, 1, and 2. The table reports the largest curvature change across all perturbations, flow steps, initial-noise samples, and direction seeds, together with the largest change in $B$ across perturbations and direction seeds. Each frame therefore has 1,440 curvature comparisons and 18 bound comparisons per budget. Bold entries identify the paper's direction counts (six for black bowl and four for cream cheese).

\begin{table}[htbp]
\centering
\caption{Direction convergence. The separated final row uses the largest tested search budget as the numerical reference. Dashes indicate comparison with itself, and only its computation time is reported. Bold entries indicate the settings used in the paper.}
\vspace{5.0pt}
\label{tab:candidate-convergence}
\small
\setlength{\tabcolsep}{4pt}
\resizebox{\linewidth}{!}{%
\begin{tabular}{rrrrrrr}
\toprule
& \multicolumn{3}{c}{Black Bowl} & \multicolumn{3}{c}{Cream Cheese} \\
\cmidrule(lr){2-4}\cmidrule(lr){5-7}
\shortstack{Displacement\\directions $m-1$} & Max. $\widehat M_k$ (\%) & Max. $B$ (\%) & Time (s) & Max. $\widehat M_k$ (\%) & Max. $B$ (\%) & Time (s) \\
\midrule
3  & 0.036812 & 0.001234 & 4.28 & 0.000681 & $2.04\times10^{-6}$ & 3.05 \\
4  & 0.036517 & 0.001208 & 6.29 & \textbf{0.000681} & $\mathbf{2.04\times10^{-6}}$ & \textbf{4.49} \\
6  & \textbf{0.036517} & \textbf{0.001201} & \textbf{8.23} & 0.000681 & $2.04\times10^{-6}$ & 5.90 \\
10 & 0.036517 & 0.001121 & 12.42 & 0.000681 & $2.04\times10^{-6}$ & 8.82 \\
18 & 0.031712 & 0.001065 & 20.50 & 0.000681 & $2.04\times10^{-6}$ & 14.64 \\
34 & 0.031712 & 0.001035 & 36.58 & $2.57\times10^{-5}$ & $9.32\times10^{-9}$ & 26.38 \\
\midrule
66 (reference) & -- & -- & 69.07 & -- & -- & 49.25 \\
\bottomrule
\end{tabular}%
}
\end{table}

Increasing the direction count from six for black bowl and four for cream cheese to 66 changes the sampled curvature by at most 0.037\% and $B$ by less than 0.0013\% across all twelve conditions and three direction seeds. The corresponding computation time increases from 8.23 to 69.07 seconds for Black Bowl and from 4.49 to 49.25 seconds for Cream Cheese. Thus, additional directions have little effect on these estimates over the tested tubes.

Table~\ref{tab:grid-convergence} shows the interpolation-grid size for numerically determining curvature. We increase the interpolation-grid size while retaining the paper's direction counts and direction seed 0. The table reports the mean remaining percentage increase to the 49-point reference across all six perturbations for each frame. Curvature changes are averaged over six perturbations, ten flow steps, and eight initial-noise samples (480 comparisons per entry), while changes in the bound $B$ are averaged over the six perturbations. Bold entries identify the paper's interpolation grids.

\begin{table}[htbp]
\centering
\caption{Interpolation-grid convergence. The separated final row uses the largest tested search budget as the numerical reference. Dashes indicate comparison with itself, and only its computation time is reported. Bold entries indicate the settings used in the paper.}
\vspace{5.0pt}
\label{tab:grid-convergence}
\small
\setlength{\tabcolsep}{4pt}
\resizebox{\linewidth}{!}{%
\begin{tabular}{rrrrrrr}
\toprule
& \multicolumn{3}{c}{Black Bowl} & \multicolumn{3}{c}{Cream Cheese} \\
\cmidrule(lr){2-4}\cmidrule(lr){5-7}
Grid points $J$ & Mean $\widehat M_k$ (\%) & Mean $B$ (\%) & Time (s) & Mean $\widehat M_k$ (\%) & Mean $B$ (\%) & Time (s) \\
\midrule
2  & $1.89\times10^{-5}$ & $4.11\times10^{-6}$ & 2.36 & 0.028869 & 0.019293 & 1.80 \\
3  & $1.89\times10^{-5}$ & $4.11\times10^{-6}$ & 3.57 & 0.010611 & 0.013439 & 2.73 \\
5  & $1.89\times10^{-5}$ & $4.11\times10^{-6}$ & 5.93 & \textbf{0.002536} & \textbf{0.002701} & \textbf{4.49} \\
7  & $\mathbf{3.15\times10^{-6}}$ & $\mathbf{6.85\times10^{-7}}$ & \textbf{8.23} & 0.000942 & 0.001073 & 6.29 \\
9  & 0 & 0 & 10.68 & 0.000720 & 0.000801 & 8.09 \\
13 & $1.55\times10^{-6}$ & $3.37\times10^{-7}$ & 15.43 & 0.000322 & 0.000403 & 11.68 \\
17 & 0 & 0 & 20.20 & 0.000184 & 0.000255 & 15.23 \\
25 & 0 & 0 & 29.84 & 0.000090 & 0.000111 & 22.38 \\
\midrule
49 (reference) & -- & -- & 58.23 & -- & -- & 44.09 \\
\bottomrule
\end{tabular}%
}
\end{table}

All displayed grids are subsets of the 49-point reference, but consecutive grid sizes do not always retain the same points. This explains the occasional nonmonotonic changes between rows.

Across all six perturbations, refining the paper's grids to 49 points changes $B$ by an average of $6.85\times10^{-7}\%$ for Black Bowl and 0.0027\% for Cream Cheese. The largest changes in $B$ are $4.11\times10^{-6}\%$ and 0.0086\%, respectively. The corresponding computation time increases from 8.23 to 58.23 seconds for Black Bowl and from 4.49 to 44.09 seconds for Cream Cheese.

The final refinement from 25 to 49 points changes $B$ by at most 0.00041\% across all twelve conditions, while individual curvature estimates change by at most 0.0136\%. These results show that substantially increasing the interpolation budget produces little additional change in the tested regime.

Together, these results support the numerical budgets chosen for the paper. Ten power iterations give median operator-norm errors of 1.37\% and 3.27\% at substantially lower cost than explicit SVD. Increasing the paper's direction counts to 66 changes $B$ by less than 0.0013\%, and increasing the interpolation grids to 49 points changes $B$ by at most 0.0086\%. Thus, substantially larger curvature-search budgets yield little additional change in the final estimates over the tested conditions, supporting the stability of the paper's direction and interpolation settings.

\subsubsection{Numerical tube containment}
\label{sec:numerical-tube-containment}

The theory guarantees tube containment under its assumptions, while finite curvature searches and power iteration can underestimate the quantities used in the numerical radius recursion. We therefore check containment directly on paired clean and perturbed trajectories. Table~\ref{tab:numerical-tube-containment} reports results for the nine tested context-displacement magnitudes from $\|\Delta c\|_F=5$ to 500, using both observations and all six perturbation families. We use the paper's numerical budgets, with eight shared Gaussian initial-noise draws per observation and ten power iterations.

For each flow step $k=1,\ldots,10$, we check
\[
\|\delta_k-\hat\delta_k\|_F \leq \hat r_k+\tau,
\qquad \tau=10^{-5},
\]
where $\delta_k$ is the actual clean-to-perturbed state displacement, $\hat\delta_k$ is its first-order prediction, and $\hat r_k$ is the numerical radius. The tolerance is absolute and expressed in normalized full-state units. Each table entry contains 96 checks from two observations, six perturbations, and eight initial-noise draws.

\begin{table}[htbp]
\centering
\caption{Numerical tube-containment failures by flow step. Entries give the percentage of checks exceeding the radius by more than $\tau=10^{-5}$. Column headings 1--10 denote flow steps.}
\vspace{5.0pt}
\label{tab:numerical-tube-containment}
\small
\setlength{\tabcolsep}{4pt}
\begin{tabular}{r*{10}{r}}
\toprule
& \multicolumn{10}{c}{\shortstack{Containment failures (\%)\\$\tau=10^{-5}$}} \\
\cmidrule(lr){2-11}
$\|\Delta c\|_F$
& 1 & 2 & 3 & 4 & 5 & 6 & 7 & 8 & 9 & 10 \\
\midrule
5   & 0 & 0 & 0 & 0 & 0 & 0 & 0 & 0 & 0 & 0 \\
10  & 0 & 0 & 0 & 0 & 0 & 2.1 & 1.0 & 0 & 0 & 0 \\
25  & 0 & 0 & 0 & 0 & 0 & 2.1 & 1.0 & 0 & 0 & 0 \\
50  & 0 & 0 & 0 & 0 & 0 & 0 & 0 & 0 & 0 & 0 \\
100 & 0 & 0 & 0 & 0 & 0 & 0 & 0 & 0 & 0 & 0 \\
150 & 0 & 0 & 0 & 0 & 0 & 0 & 0 & 0 & 0 & 0 \\
250 & 0 & 0 & 0 & 0 & 0 & 0 & 0 & 0 & 0 & 0 \\
375 & 0 & 0 & 0 & 0 & 0 & 0 & 0 & 0 & 0 & 0 \\
500 & 0 & 0 & 0 & 0 & 0 & 0 & 0 & 0 & 0 & 0 \\
\bottomrule
\end{tabular}

\end{table}

Across these nine magnitudes, 6 of 8,640 checks (0.069\%) exceed the radius by more than the stated tolerance. Three occur at $\|\Delta c\|_F=10$ and three at 25. Their maximum excesses beyond the original radius are $1.10\times10^{-5}$ and $3.77\times10^{-5}$, respectively, without subtracting the tolerance. The other seven tested magnitudes have no failures under this criterion. These measurements show that containment failures above the stated tolerance are infrequent and small in absolute magnitude over the tested range.

\subsubsection{First-order and nonlinear contributions}
\label{sec:first-order-contributions}

Equation \ref{eq:w2_directional_curvature_bound} bounds the action-distribution shift under the theorem's assumptions by combining first-order sensitivity with nonlinear control. The numerical first-order prediction is accurate in many of the tested conditions in the low perturbation regime. We use it here as a diagnostic to show the contribution of the nonlinear part of the bound.

Let $a_i$ and $\hat a_i$ be the actual and first-order predicted executed-action displacements for the same initial-noise draw. We report $D=\operatorname{RMS}(a_i)$, $\hat D=\operatorname{RMS}(\hat a_i)$, and the vector error $R=\operatorname{RMS}(a_i-\hat a_i)$. Here $B$ is the full numerical estimate. Its nonlinear part is $B-\hat D$, which can be obtained directly from the table. Vector error includes both magnitude and direction differences, which a comparison of magnitudes alone can miss. With $n=8$, the RMS equation is $\operatorname{RMS}(a_i)=(\frac{1}{n}\sum_i\|a_i\|_2^2)^{1/2}$.

We reuse the original study's curvature estimates and numerical settings, with ten power iterations. All quantities in these tables use the same eight initial-noise draws used for curvature estimation in Table~\ref{tab:theorem1-all-magnitudes}. Table~\ref{tab:theorem1-all-magnitudes} averages its first-order term over 128 draws, whereas here we average it over the matching eight draws and retain the original nonlinear term. Thus, small differences in $B$ reflect only the first-order sample average. The curvature search uses six directions and seven interpolation points for black bowl, and four directions and five interpolation points for cream cheese. The first-order prediction uses the measured context change and derivatives along the clean flow trajectory. Tables~\ref{tab:first-order-black-bowl} and~\ref{tab:first-order-cream-cheese} include all six perturbation families at magnitudes 25, 100, and 250.

\begin{table}[htbp]
\centering
\caption{Matched first-order and nonlinear contributions for black bowl.}
\vspace{5.0pt}
\label{tab:first-order-black-bowl}
\small
\setlength{\tabcolsep}{4pt}
\begin{tabular}{lrrrrr}
\toprule
Perturbation & $\|\Delta c\|_F$ & Measured $D$ & First order $\hat D$ & Full estimate $B$ & \shortstack{Vector error\\$R$} \\
\midrule
Brightness & 25 & 0.00914 & 0.00911 & 0.00955 & 0.00006 \\
 & 100 & 0.03780 & 0.03731 & 0.04546 & 0.00117 \\
 & 250 & 0.12673 & 0.12116 & 0.21169 & 0.01157 \\
\midrule
Contrast & 25 & 0.01191 & 0.01192 & 0.01227 & 0.00004 \\
 & 100 & 0.05097 & 0.05132 & 0.05761 & 0.00084 \\
 & 250 & 0.13339 & 0.13646 & 0.19846 & 0.00882 \\
\midrule
Patch noise & 25 & 0.01304 & 0.01302 & 0.01334 & 0.00008 \\
 & 100 & 0.04146 & 0.04153 & 0.04475 & 0.00118 \\
 & 250 & 0.24917 & 0.24272 & 0.26712 & 0.01182 \\
\midrule
Patch blur & 25 & 0.01603 & 0.01608 & 0.01655 & 0.00014 \\
 & 100 & 0.09087 & 0.09136 & 0.09719 & 0.00194 \\
 & 250 & 0.28707 & 0.28137 & 0.35533 & 0.02276 \\
\midrule
Patch saturation & 25 & 0.01241 & 0.01234 & 0.01402 & 0.00014 \\
 & 100 & 0.04210 & 0.04177 & 0.06456 & 0.00183 \\
 & 250 & 0.18405 & 0.17369 & 0.41947 & 0.04357 \\
\midrule
Patch warp & 25 & 0.02260 & 0.02268 & 0.02325 & 0.00016 \\
 & 100 & 0.07082 & 0.07234 & 0.08045 & 0.00299 \\
 & 250 & 0.19374 & 0.18699 & 0.26126 & 0.01526 \\
\bottomrule
\end{tabular}
\end{table}

\begin{table}[htbp]
\centering
\caption{Matched first-order and nonlinear contributions for cream cheese.}
\vspace{5.0pt}
\label{tab:first-order-cream-cheese}
\small
\setlength{\tabcolsep}{4pt}
\begin{tabular}{lrrrrr}
\toprule
Perturbation & $\|\Delta c\|_F$ & Measured $D$ & First order $\hat D$ & Full estimate $B$ & \shortstack{Vector error\\$R$} \\
\midrule
Brightness & 25 & 0.02201 & 0.02202 & 0.02372 & 0.00011 \\
 & 100 & 0.08128 & 0.08139 & 0.10791 & 0.00148 \\
 & 250 & 0.05062 & 0.05148 & 0.06282 & 0.00233 \\
\midrule
Contrast & 25 & 0.02761 & 0.02760 & 0.02973 & 0.00018 \\
 & 100 & 0.11511 & 0.11485 & 0.16589 & 0.00330 \\
 & 250 & 0.28601 & 0.28408 & 0.87702 & 0.02134 \\
\midrule
Patch noise & 25 & 0.01036 & 0.01036 & 0.01163 & 0.00004 \\
 & 100 & 0.02017 & 0.01984 & 0.02970 & 0.00064 \\
 & 250 & 0.07539 & 0.07291 & 0.15560 & 0.00539 \\
\midrule
Patch blur & 25 & 0.00569 & 0.00570 & 0.00603 & 0.00002 \\
 & 100 & 0.02243 & 0.02262 & 0.02880 & 0.00038 \\
 & 250 & 0.09032 & 0.09105 & 0.14577 & 0.00401 \\
\midrule
Patch saturation & 25 & 0.01852 & 0.01851 & 0.01929 & 0.00005 \\
 & 100 & 0.07418 & 0.07418 & 0.08998 & 0.00088 \\
 & 250 & 0.10858 & 0.10984 & 0.16926 & 0.00418 \\
\midrule
Patch warp & 25 & 0.00809 & 0.00808 & 0.00884 & 0.00002 \\
 & 100 & 0.02783 & 0.02764 & 0.04922 & 0.00044 \\
 & 250 & 0.07008 & 0.06905 & 9.51113 & 0.00470 \\
\bottomrule
\end{tabular}
\end{table}

At $\|\Delta c\|_F=250$, first order underestimates $D$ by more than $10^{-5}$ in 8 of 12 conditions. The full estimate covers $D$ and the nonlinear part of the bound covers $R$ in all 36. For patch blur, $R=0.02276$ and $B=1.24D$, showing one example of informative nonlinear control even when the first-order magnitude is close.

\subsubsection{Empirical visual changes in the local perturbation regime}
\label{sec:visual-severity}

Here we show a few examples in which the selected context-displacement magnitudes correspond to visible image changes. For these examples, our bound also remains informative.

\begin{figure}[htbp]
\centering
\includegraphics[width=0.8\linewidth]{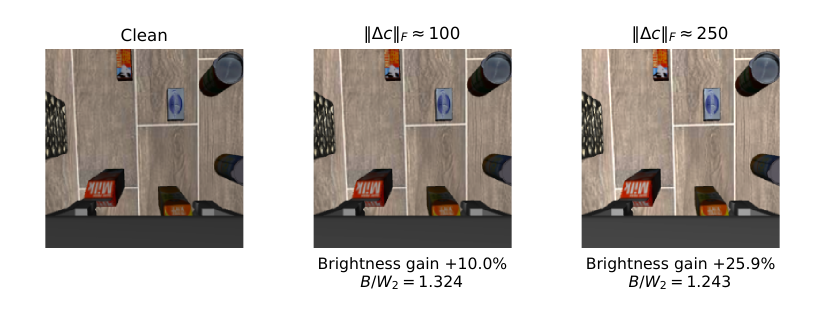}
\vspace{-25.0pt} 
\caption{Global brightness changes for the LIBERO cream-cheese observation. The wrist-camera images are shown at context-displacement magnitudes near 100 and 250, with their brightness gains and ratios $B/W_2$ of the numerical estimate to the empirical Wasserstein-2 distance.}
\label{fig:libero-brightness-severity}
\end{figure}

Figure~\ref{fig:libero-brightness-severity} shows the cream-cheese observation under increasing brightness gains. At $\|\Delta c\|_F\approx250$, a 25.9\% gain produces a visible change while the numerical estimate remains $B=1.243W_2$, where $W_2$ is the empirical Wasserstein-2 distance.

\begin{figure}[htbp]
\centering
\includegraphics[width=0.8\linewidth]{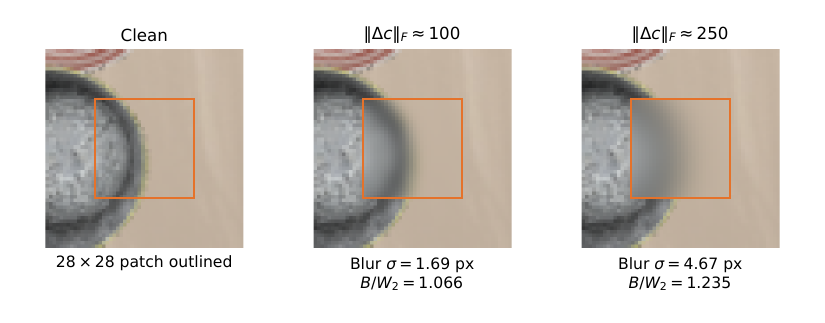}
\vspace{-25.0pt}
\caption{Local blur for the LIBERO black-bowl observation. Each panel shows the same enlarged crop, with the affected $28\times28$ patch outlined.}
\label{fig:libero-blur-severity}
\end{figure}

Figure~\ref{fig:libero-blur-severity} shows an enlarged black-bowl region with blur restricted to the outlined $28\times28$ patch. At $\|\Delta c\|_F\approx250$, the blur standard deviation is 4.67 pixels and $B=1.235W_2$. Ratios are calculated from Table~\ref{tab:theorem1-all-magnitudes}.

\subsection{Additional analysis from DROID}
\label{sec:droid-towel}

\begin{figure}[t]
\centering
\includegraphics[width=0.9\linewidth]{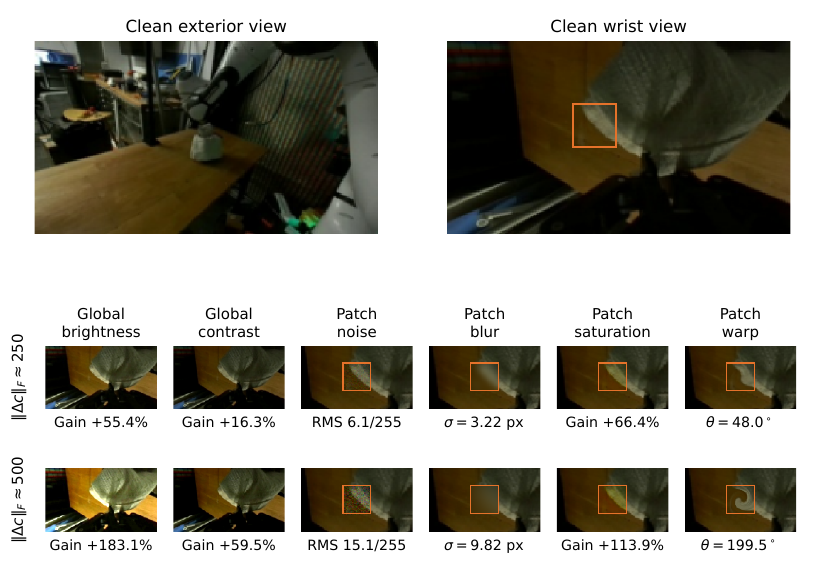}
\vspace{-10.0pt}
\caption{Additional DROID \citep{khazatsky2025droidlargescaleinthewildrobot} towel observation. The top row shows both camera views used by the policy. The lower rows show all six perturbation families at $\|\Delta c\|_F\approx250$ and 500. Brightness and contrast show the full wrist image. The remaining panels show a crop of the wrist scene with the affected $28\times28$ patch outlined. Labels give gain changes, noise RMS pixel change on a 0--255 scale, blur standard deviation in pixels, and peak warp angle. Padding is omitted for display only.}
\label{fig:droid-towel-observation}
\end{figure}

We extend the analysis to a real towel observation using the DROID-finetuned \citep{khazatsky2025droidlargescaleinthewildrobot} $\pi_{0.5}$ checkpoint (\href{https://huggingface.co/lerobot/pi05_droid/}{\texttt{lerobot/pi05\_droid}}). Figure~\ref{fig:droid-towel-observation} shows both camera views and all six perturbation families. Brightness and contrast act globally on the wrist-camera image, while noise, blur, saturation, and warp act within a $28\times28$ patch.

\begin{figure}[ht]
    \centering
\includegraphics[width=0.8\linewidth]{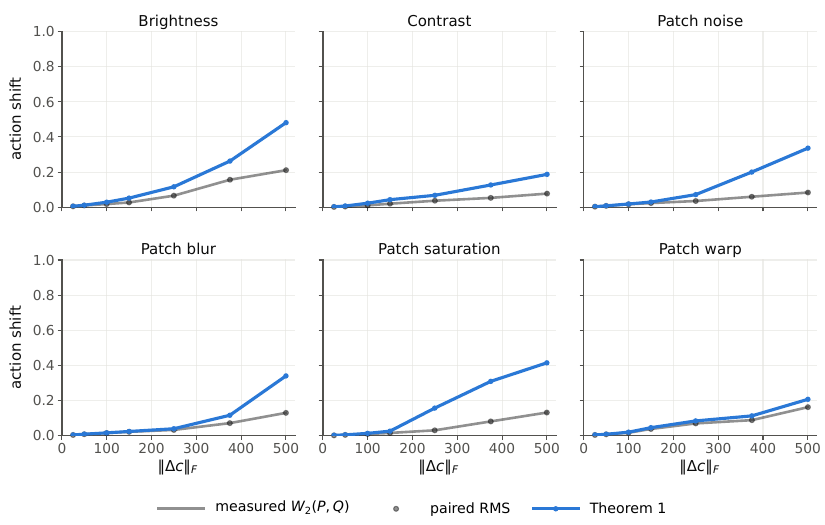}
\caption{Theorem \ref{thm:w2_directional_curvature} estimates for the DROID towel observation. The blue curve is $B$, the gray curve is empirical $W_2$, and gray dots show paired RMS displacement. All quantities use eight matched initial-noise draws at context magnitudes 25, 50, 100, 150, 250, 375, and 500. The output metric is the full predicted action chunk in normalized coordinates.}
\label{fig:droid-towel-bound}
\end{figure}

Figure~\ref{fig:droid-towel-bound} and Table~\ref{tab:droid-towel-decomposition} compare the  Theorem \ref{thm:w2_directional_curvature} bound $B$ with empirical Wasserstein-2 displacement. All quantities use the same eight initial-noise draws, 100 power iterations, six displacement directions, and seven interpolation points. The output metric uses the full predicted 15-step action chunk in eight normalized action coordinates. 

At $\|\Delta c\|_F\approx250$, a 55.4\% global brightness gain gives $B=1.764W_2$, while patch blur with a standard deviation of 3.22 pixels gives $B=1.202W_2$. Patch warp remains tight at magnitude 500, with $B=1.275W_2$. Tightness varies across perturbations. This additional observation illustrates applicability beyond the simulated LIBERO dataset for more realistic observations.

\begin{table}[ht]
\centering
\caption{DROID towel observation. Empirical Wasserstein-2 displacement, first-order term, nonlinear part, and numerical Theorem 1 estimate over the same eight initial-noise draws. Brightness and contrast are global, and the remaining perturbations are local. Values are rounded independently.}
\vspace{10.0pt}
\label{tab:droid-towel-decomposition}
\small
\setlength{\tabcolsep}{3pt}
\begin{tabular}{lrrrrr}
\toprule
Perturbation & $\|\Delta c\|_F$ & Measured $W_2$ & First order $\hat D$ & Nonlinear $B-\hat D$ & \textbf{Bound $\boldsymbol{B}$} \\
\midrule
Brightness & 25 & 0.00533 & 0.00533 & 0.00030 & \textbf{0.00563} \\
 & 50 & 0.01010 & 0.01009 & 0.00161 & \textbf{0.01169} \\
 & 100 & 0.01825 & 0.01808 & 0.01079 & \textbf{0.02887} \\
 & 150 & 0.02719 & 0.02660 & 0.02545 & \textbf{0.05205} \\
 & 250 & 0.06595 & 0.06456 & 0.05174 & \textbf{0.11630} \\
 & 375 & 0.15662 & 0.15819 & 0.10475 & \textbf{0.26294} \\
 & 500 & 0.21104 & 0.20814 & 0.27336 & \textbf{0.48150} \\
\midrule
Contrast & 25 & 0.00188 & 0.00193 & 0.00066 & \textbf{0.00258} \\
 & 50 & 0.00415 & 0.00432 & 0.00297 & \textbf{0.00729} \\
 & 100 & 0.01062 & 0.01109 & 0.01200 & \textbf{0.02309} \\
 & 150 & 0.02024 & 0.02099 & 0.02218 & \textbf{0.04317} \\
 & 250 & 0.03717 & 0.03835 & 0.02969 & \textbf{0.06804} \\
 & 375 & 0.05336 & 0.05518 & 0.07155 & \textbf{0.12673} \\
 & 500 & 0.07766 & 0.08607 & 0.10116 & \textbf{0.18724} \\
\midrule
Patch noise & 25 & 0.00335 & 0.00335 & 0.00007 & \textbf{0.00342} \\
 & 50 & 0.00792 & 0.00793 & 0.00026 & \textbf{0.00819} \\
 & 100 & 0.01695 & 0.01699 & 0.00163 & \textbf{0.01862} \\
 & 150 & 0.02383 & 0.02400 & 0.00591 & \textbf{0.02991} \\
 & 250 & 0.03559 & 0.03560 & 0.03639 & \textbf{0.07199} \\
 & 375 & 0.05981 & 0.05867 & 0.14160 & \textbf{0.20027} \\
 & 500 & 0.08388 & 0.08388 & 0.25248 & \textbf{0.33636} \\
\midrule
Patch blur & 25 & 0.00440 & 0.00442 & 0.00007 & \textbf{0.00449} \\
 & 50 & 0.00863 & 0.00868 & 0.00026 & \textbf{0.00894} \\
 & 100 & 0.01533 & 0.01546 & 0.00105 & \textbf{0.01651} \\
 & 150 & 0.02238 & 0.02216 & 0.00229 & \textbf{0.02445} \\
 & 250 & 0.03320 & 0.03242 & 0.00749 & \textbf{0.03991} \\
 & 375 & 0.07179 & 0.06822 & 0.04838 & \textbf{0.11660} \\
 & 500 & 0.13019 & 0.12199 & 0.21838 & \textbf{0.34037} \\
\midrule
Patch saturation & 25 & 0.00226 & 0.00224 & 0.00008 & \textbf{0.00233} \\
 & 50 & 0.00487 & 0.00487 & 0.00027 & \textbf{0.00515} \\
 & 100 & 0.01002 & 0.01019 & 0.00343 & \textbf{0.01363} \\
 & 150 & 0.01596 & 0.01666 & 0.00950 & \textbf{0.02617} \\
 & 250 & 0.03088 & 0.03808 & 0.11922 & \textbf{0.15730} \\
 & 375 & 0.08153 & 0.08617 & 0.22330 & \textbf{0.30947} \\
 & 500 & 0.13205 & 0.13301 & 0.28181 & \textbf{0.41482} \\
\midrule
Patch warp & 25 & 0.00454 & 0.00455 & 0.00006 & \textbf{0.00461} \\
 & 50 & 0.00815 & 0.00817 & 0.00031 & \textbf{0.00848} \\
 & 100 & 0.01716 & 0.01723 & 0.00308 & \textbf{0.02031} \\
 & 150 & 0.03857 & 0.03922 & 0.00675 & \textbf{0.04598} \\
 & 250 & 0.07015 & 0.07162 & 0.01275 & \textbf{0.08438} \\
 & 375 & 0.08876 & 0.09217 & 0.02096 & \textbf{0.11313} \\
 & 500 & 0.16261 & 0.16365 & 0.04367 & \textbf{0.20733} \\
\bottomrule
\end{tabular}
\end{table}

\subsection{Numerical Calculation of Probabilistic Bound and Additional Results}
\label{sec:numerical_prob_bound}

\begin{figure}[h!]
    \centering
    \includegraphics[width=0.8\linewidth]{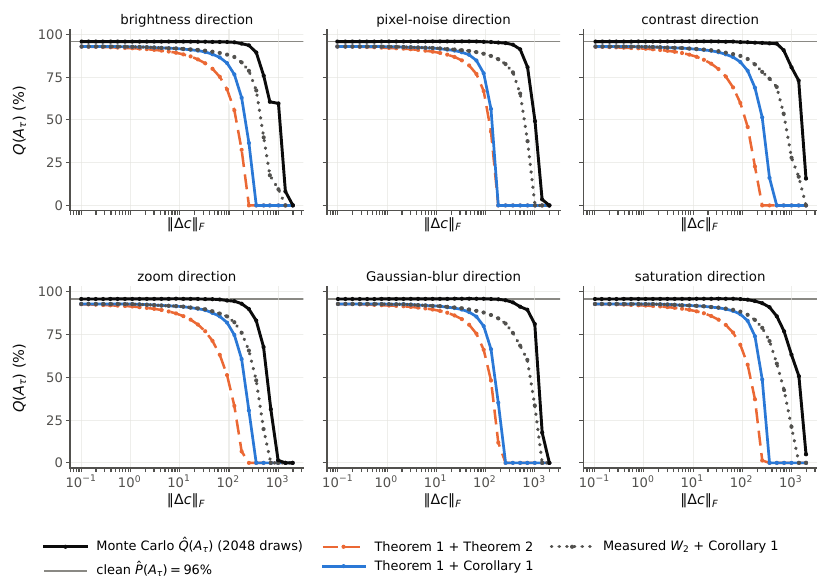}
    \caption{Probabilistic lower bound of $Q(A_{0.95})$. Corollary 1 empirically gives a tighter lower bound on $Q(A_{0.95})$ compared to Theorem 2. Using the measured $W_2$ gives a much more accurate estimate after large changes in context.}
    \label{fig:prob_bound}
\end{figure}

We define the retained region by thresholding the negative log KDE density at a level calibrated for 95\% clean coverage. We fit the KDE using \texttt{scipy.stats.gaussian\_kde(X)} with default settings, where the columns of \texttt{X} contain the projected clean fitting samples. Figure~\ref{fig:level_set} uses five components explaining 64.3\% of clean variance, while Figure~\ref{fig:prob_bound} uses three explaining 51.3\%. We use three separate sets of 2048 clean action samples for PCA and KDE fitting, density-threshold calibration, and evaluation. For Figure~\ref{fig:level_set}, we compute margin lower bounds analytically using the density gradient and a curvature bound determined by the Gaussian kernel covariance.

The following pseudocode summarizes the five-dimensional margin calculation and the translation-adjusted retention estimate used in Figure~\ref{fig:level_set}.
\begin{quote}
\begin{algorithmic}
\State Fit a KDE to clean PCA samples $X$ using \texttt{scipy.stats.gaussian\_kde}.
\State Define $f(x)=-\log\hat p(x)$, where $\hat p$ is the fitted KDE.
\State Set $\tau$ to the 95th percentile of $f$ on separate calibration samples.
\State Set $L$ to the reciprocal of the smallest eigenvalue of the KDE covariance.
\For{each separate evaluation sample, translated as in Corollary~\ref{crl:probabilistic_w2_bound_translation}}
    \State Compute $g=\|\nabla f(x)\|_2$ and $s=\max\{\tau-f(x),0\}$.
    \State Compute the margin $\underline d(x)=(\sqrt{g^2+2Ls}-g)/L$.
\EndFor
\State Apply Eq.~\ref{eq:empirical_probabilistic_bound} using these margins and the residual budget $\widehat b$ in place of $\widehat B$.
\end{algorithmic}
\end{quote}
For Figure~\ref{fig:level_set}, $\tau=0.545889534$, $L=(0.051230060)^{-2}$, and $\widehat b=0.013030890$, giving $0.820366$, reported as 82\%.

We use margin lower bounds $\underline d_i\le d(\va_i,A_\tau^c)$, obtained from a KDE curvature bound for the five-component region and a grid distance transform with interpolation correction for the three-component region. The plug-in probability estimate is
\begin{equation}
    \widehat L
    =
    \max_{\lambda\ge0}
    \left\{
        \frac{1}{M}\sum_{i=1}^{M}
        \min\{1,\lambda\underline d_i^2\}
        -
        \lambda\widehat B^2
    \right\},
    \qquad M=2048.
    \label{eq:empirical_probabilistic_bound}
\end{equation}
For Corollary~\ref{crl:probabilistic_w2_bound_translation}, we use margins at $\va_i+\widehat m$ and the residual budget $\widehat b$. The measured-distance comparison recomputes optimal assignment after subtracting $\widehat m$ from perturbed samples. All reported probability bounds are numerical estimates without population-level confidence guarantees.

Figure~\ref{fig:prob_bound} shows how Corollary~\ref{crl:probabilistic_w2_bound_translation} can improve the probability estimate by accounting for the predicted translation. The following results use the same global image perturbations applied to both cameras as the curvature ablation. For the comparison labeled ``Measured $W_2$ + Corollary 1,'' we subtract $\widehat m$ from the perturbed action samples and recompute optimal assignment to obtain $W_2(\widehat P,\widehat Q-\widehat m)$. This empirical residual distance replaces $\widehat b$ in the probability calculation. The comparison assesses the conservatism of the estimated residual budget, while still retaining the effects of the chosen region, margin lower bounds, and finite sampling.

As context magnitude increases, the probability estimates become more conservative. At $\|\Delta\vc\|_F\approx254$, translation-adjusted estimates remain positive for zoom, brightness, contrast, and saturation, whereas the corresponding unshifted estimates are zero or nearly zero. For Gaussian blur and pixel noise, both estimates are zero despite observed coverage near $95\%$. Thus, an uninformative probability estimate does not imply that typical clean actions are no longer retained. It indicates that the estimated distribution-shift budget and region margins no longer provide useful control of that probability.

\subsection{Observation Identifiers}
We use \texttt{spatial\_t0\_step20} and \texttt{object\_t1\_step10}, where the identifier specifies the LIBERO suite, zero-based task index, and number of environment steps in the policy's rollout. Both rollouts start from LIBERO initial state 0 with reset seed 1000. We save the MuJoCo state and instruction at the selected step and re-render both camera views from that state. 

\subsection{Details on Flow Matching}

Algorithm details for flow matching \citep{lipman2023flowmatchinggenerativemodeling}  (supplemental to preliminaries in the main text) are provided in Algorithms \ref{alg:conditional_flow_matching} and \ref{alg:flow_sampling_euler}. Algorithm \ref{alg:conditional_flow_matching} outlines the training procedure for flow matching. Note that for VLAs with flow matching heads such as $\pi_{0.5}$, this training procedure is integrated with the VLM. Additionally, $\pi_{0.5}$ uses a non-uniform distribution for sampling training times \citep{intelligence2025pi05visionlanguageactionmodelopenworld}. 

\begin{algorithm}[h!]
\caption{Conditional Flow Matching Training with a Linear Probability Path
\citep{lipman2023flowmatchinggenerativemodeling}}
\label{alg:conditional_flow_matching}
\begin{algorithmic}[1]
\Require Dataset $(x,c)\sim p_{\mathrm{data}}$, reference distribution $p_0$,
velocity field $u_t^\theta$
\For{each mini-batch}
    \State Sample $(x,c)\sim p_{\mathrm{data}}$
    \State Sample $z_0\sim p_0$
    \State Sample $t\sim\mathcal{U}[0,1]$
    \State Set $z_t=(1-t)z_0+tx$
    \State Set target velocity $u_t^{\mathrm{target}}=x-z_0$
    \State Take a gradient step on $\|u_t^\theta(z_t\mid c)-u_t^{\mathrm{target}}\|_2^2$
\EndFor
\end{algorithmic}
\end{algorithm}

Algorithm \ref{alg:flow_sampling_euler} goes over a simple conditional sampling procedure at inference time for a given trained flow model. A sample is drawn from an initial distribution $p_0$ (Standard Gaussian in our work) and is iteratively updated with the Euler approximation of the flow.

\begin{algorithm}[h!]
\caption{Euler Sampling from a Conditional Flow Model}
\label{alg:flow_sampling_euler}
\begin{algorithmic}[1]
\Require Velocity field $u_t^\theta$, conditioning context $c$,
number of Euler steps $N$, reference distribution $p_0$
\State Sample $z_0\sim p_0$
\State Set $h=\frac{1}{N}$
\For{$k=0,\ldots,N-1$}
    \State Set $t_k=\frac{k}{N}$
    \State Update $z_{k+1}=z_k+h\,u_{t_k}^\theta(z_k\mid c)$
\EndFor
\State \Return $z_N$
\end{algorithmic}
\end{algorithm}

\subsection{Accounting for Context Approximation in the Bound}
\label{app:observation_bound}

The main bound assumes that the context change $\Delta\vc$ is measured by evaluating the VLM on both clean and perturbed observations. Here we extend the analysis to bound action-distribution shifts directly from a specified visual perturbation, without requiring the measured context change. We use the first-order context prediction $\widehat{\Delta\vc}=\mJ_{\mathrm{VLM}}(\vo)\Delta\vo$,
where $\Delta\vo=\vo'-\vo$ changes only the visual input. When $\Delta\vo=\mathbf{0}$, the paired trajectories coincide and the distribution shift is zero. We therefore consider $\Delta\vo\ne\mathbf{0}$ below.

Define
\begin{equation}
    \vv_o
    =
    \frac{\Delta\vo}{\|\Delta\vo\|_F},
    \qquad
    M_{\vv_o}^{\mathrm{VLM}}
    =
    \sup_{s\in[0,1]}
    \left\|
        \nabla^2VLM(\vo+s\Delta\vo)
        [\vv_o,\vv_o]
    \right\|_F.
    \label{eq:vlm_directional_curvature}
\end{equation}
Assume the backbone is twice continuously differentiable on a neighborhood of this segment and $M_{\vv_o}^{\mathrm{VLM}}$ is finite. The integral Taylor remainder gives
\begin{equation}
    \|\Delta\vc-\widehat{\Delta\vc}\|_F
    \le
    \frac12 M_{\vv_o}^{\mathrm{VLM}}\|\Delta\vo\|_F^2.
    \label{eq:context_prediction_error_bound}
\end{equation}

The first-order state prediction now uses the predicted context change,
\begin{equation}
    \hat{\boldsymbol{\delta}}_0=\mathbf{0},
    \qquad
    \hat{\boldsymbol{\delta}}_{k+1}
    =
    \mJ_k^z\hat{\boldsymbol{\delta}}_k
    +
    \mJ_k^c\widehat{\Delta\vc}.
    \label{eq:observation_state_prediction}
\end{equation}
Unlike the main construction, the curvature tube must account for uncertainty in both the state displacement and the context change. We use $\overline M_k$ for the corresponding magnitude-weighted curvature supremum over segments generated by joint displacements $(\vd,\boldsymbol{\eta})$ satisfying $\|\vd-\hat{\boldsymbol{\delta}}_k\|_F\le r_k$ and $\|\boldsymbol{\eta}-\widehat{\Delta\vc}\|_F\le\frac12 M_{\vv_o}^{\mathrm{VLM}}\|\Delta\vo\|_F^2$.
Its definition otherwise follows Equation~\ref{eq:flow_tube_curvature}, with the candidate context displacement also varied in the supremum. At interpolation parameter $s$, the state and context radii are $sr_k$ and $\frac{s}{2}M_{\vv_o}^{\mathrm{VLM}}\|\Delta\vo\|_F^2$, respectively.

Starting from $r_0=0$, propagate the prediction-error radius as
\begin{equation}
    r_{k+1}
    =
    \|\mJ_k^z\|_{\mathrm{op}}r_k
    +
    \frac12
    \|\mJ_k^c\|_{\mathrm{op}}
    M_{\vv_o}^{\mathrm{VLM}}\|\Delta\vo\|_F^2
    +
    \frac h2\overline M_k.
    \label{eq:observation_envelope_recursion}
\end{equation}
Subtracting Equation~\ref{eq:observation_state_prediction} from the exact displacement recursion introduces the additional term $\mJ_k^c(\Delta\vc-\widehat{\Delta\vc})$. The same induction as in the main proof therefore gives $\|\boldsymbol{\delta}_k-\hat{\boldsymbol{\delta}}_k\|_F\le r_k$ and $\|\ve_k\|_F\le\frac h2\overline M_k$.

Under the same smoothness and moment assumptions as Theorem~\ref{thm:w2_directional_curvature}, and assuming the expectations below are finite, the shared-noise coupling yields
\begin{align}
    W_2(P_k,Q_k)
    \le{}& \bigl(\E[\|\hat{\boldsymbol{\delta}}_k\|_F^2]\bigr)^{1/2}
    +\frac12 M_{\vv_o}^{\mathrm{VLM}}\|\Delta\vo\|_F^2
    \Biggl(\E\Biggl[
        \biggl\|\sum_{\ell=0}^{k-1}\mT_{k,\ell+1}\mJ_\ell^c\biggr\|_{\mathrm{op}}^2
    \Biggr]\Biggr)^{1/2}
    \nonumber\\
    &+\frac h2\Biggl(\E\Biggl[
        \biggl(\sum_{\ell=0}^{k-1}\|\mT_{k,\ell+1}\|_{\mathrm{op}}\overline M_\ell\biggr)^2
    \Biggr]\Biggr)^{1/2}.
    \label{eq:w2_observation_bound}
\end{align}
The expectation is over the shared initial noise. The context approximation error is the same at every flow step, allowing its propagation operators to be summed before taking the operator norm in the second term.

The three terms capture the first-order observation response, propagated VLM approximation error, and accumulated nonlinear flow remainder. For executed actions, use $S\hat{\boldsymbol{\delta}}_N$ in the first term and replace $\mT_{N,\ell+1}$ by $S\mT_{N,\ell+1}$ in the other two terms; the radius recursion remains unchanged.

This extension requires controlling both the VLM curvature and flow curvature over a tube with uncertain context. It introduces an additional context-approximation term and requires controlling flow curvature over candidate context displacements as well as state displacements. These additional uncertainties can make the bound more conservative than when the context change is measured directly, while the size of the context tensor ($>$ 5 million for $\pi_{0.5}$) makes the curvature calculation computationally demanding.

\clearpage
\subsection{Tabular Data for Main Paper Plots}
\label{sec:tabular_data}
\begin{table}[ht!]
    \centering
    \caption{Empirical Wasserstein-2 distances and numerical Theorem~\ref{thm:w2_directional_curvature} estimates at all 10 evaluated context magnitudes for both observations.}
    \label{tab:theorem1-all-magnitudes}
    \resizebox{\ifdim\width>\linewidth\linewidth\else\width\fi}{!}{%
\setlength{\tabcolsep}{2.5pt}%
\begin{tabular}{
    l
    l |
    *{10}{C{1.35cm}}
}
\toprule

&
& \multicolumn{10}{c}{$\|\Delta c\|_F$} \\
\cmidrule(lr){3-12}

\textbf{Action Shift}
& \textbf{Metric}
& \multicolumn{1}{c}{1}
& \multicolumn{1}{c}{5}
& \multicolumn{1}{c}{10}
& \multicolumn{1}{c}{25}
& \multicolumn{1}{c}{50}
& \multicolumn{1}{c}{100}
& \multicolumn{1}{c}{150}
& \multicolumn{1}{c}{250}
& \multicolumn{1}{c}{375}
& \multicolumn{1}{c}{500} \\
\midrule
\multicolumn{12}{l}{\textbf{LIBERO Spatial: Black Bowl}} \\
\addlinespace[2pt]

\multirow{2}{*}{Brightness}
& $W_2$
& 0.00036 & 0.0018 & 0.0036 & 0.0091 & 0.018 & 0.038 & 0.062 & 0.13 & 0.21 & 0.41 \\
& \textbf{Thm.~1}
& \textbf{0.00036} & \textbf{0.0018} & \textbf{0.0037} & \textbf{0.0095} & \textbf{0.020} & \textbf{0.045} & \textbf{0.083} & \textbf{0.21} & \textbf{0.48} & \textbf{0.57} \\
\addlinespace[2pt]

\multirow{2}{*}{Contrast}
& $W_2$
& 0.00047 & 0.0024 & 0.0047 & 0.012 & 0.024 & 0.051 & 0.085 & 0.13 & 0.16 & 0.20 \\
& \textbf{Thm.~1}
& \textbf{0.00047} & \textbf{0.0024} & \textbf{0.0048} & \textbf{0.012} & \textbf{0.026} & \textbf{0.058} & \textbf{0.10} & \textbf{0.20} & \textbf{0.37} & \textbf{0.69} \\
\addlinespace[2pt]

\multirow{2}{*}{Patch noise}
& $W_2$
& 0.0011 & 0.0049 & 0.0084 & 0.013 & 0.015 & 0.041 & 0.093 & 0.25 & 0.71 & 1.2 \\
& \textbf{Thm.~1}
& \textbf{0.0011} & \textbf{0.0049} & \textbf{0.0085} & \textbf{0.013} & \textbf{0.016} & \textbf{0.044} & \textbf{0.10} & \textbf{0.27} & \textbf{0.82} & \textbf{1.6} \\
\addlinespace[2pt]

\multirow{2}{*}{Patch blur}
& $W_2$
& 0.00068 & 0.0034 & 0.0067 & 0.016 & 0.032 & 0.092 & 0.15 & 0.29 & 0.53 & 0.84 \\
& \textbf{Thm.~1}
& \textbf{0.00068} & \textbf{0.0034} & \textbf{0.0068} & \textbf{0.017} & \textbf{0.034} & \textbf{0.098} & \textbf{0.16} & \textbf{0.35} & \textbf{0.78} & \textbf{1.4} \\
\addlinespace[2pt]

\multirow{2}{*}{Patch saturation}
& $W_2$
& 0.00081 & 0.0038 & 0.0069 & 0.013 & 0.018 & 0.042 & 0.083 & 0.18 & 0.33 & 0.55 \\
& \textbf{Thm.~1}
& \textbf{0.00081} & \textbf{0.0038} & \textbf{0.0071} & \textbf{0.014} & \textbf{0.024} & \textbf{0.064} & \textbf{0.14} & \textbf{0.42} & \textbf{1.1} & \textbf{2.9} \\
\addlinespace[2pt]

\multirow{2}{*}{Patch warp}
& $W_2$
& 0.00083 & 0.0043 & 0.0088 & 0.023 & 0.042 & 0.071 & 0.11 & 0.19 & 0.33 & 0.50 \\
& \textbf{Thm.~1}
& \textbf{0.00083} & \textbf{0.0043} & \textbf{0.0089} & \textbf{0.023} & \textbf{0.045} & \textbf{0.080} & \textbf{0.12} & \textbf{0.26} & \textbf{0.67} & \textbf{2.2} \\

\midrule
\multicolumn{12}{l}{\textbf{LIBERO Object: Cream Cheese}} \\
\addlinespace[2pt]

\multirow{2}{*}{Brightness}
& $W_2$
& 0.00088 & 0.0044 & 0.0088 & 0.022 & 0.044 & 0.081 & 0.10 & 0.050 & 0.22 & 0.42 \\
& \textbf{Thm.~1}
& \textbf{0.00088} & \textbf{0.0044} & \textbf{0.0090} & \textbf{0.024} & \textbf{0.051} & \textbf{0.11} & \textbf{0.15} & \textbf{0.063} & \textbf{0.40} & \textbf{1.6} \\
\addlinespace[2pt]

\multirow{2}{*}{Contrast}
& $W_2$
& 0.0011 & 0.0054 & 0.011 & 0.028 & 0.056 & 0.12 & 0.17 & 0.29 & 0.43 & 0.54 \\
& \textbf{Thm.~1}
& \textbf{0.0011} & \textbf{0.0055} & \textbf{0.011} & \textbf{0.030} & \textbf{0.066} & \textbf{0.17} & \textbf{0.32} & \textbf{0.88} & \textbf{2.4} & \textbf{6.0} \\
\addlinespace[2pt]

\multirow{2}{*}{Patch noise}
& $W_2$
& 0.00064 & 0.0031 & 0.0058 & 0.010 & 0.013 & 0.020 & 0.033 & 0.076 & 0.17 & 0.25 \\
& \textbf{Thm.~1}
& \textbf{0.00064} & \textbf{0.0032} & \textbf{0.0060} & \textbf{0.012} & \textbf{0.016} & \textbf{0.029} & \textbf{0.053} & \textbf{0.16} & \textbf{0.51} & \textbf{1.1} \\
\addlinespace[2pt]

\multirow{2}{*}{Patch blur}
& $W_2$
& 0.00021 & 0.0011 & 0.0021 & 0.0058 & 0.013 & 0.023 & 0.022 & 0.089 & 0.24 & 0.35 \\
& \textbf{Thm.~1}
& \textbf{0.00021} & \textbf{0.0011} & \textbf{0.0022} & \textbf{0.0061} & \textbf{0.014} & \textbf{0.029} & \textbf{0.035} & \textbf{0.14} & \textbf{0.56} & \textbf{0.94} \\
\addlinespace[2pt]

\multirow{2}{*}{Patch saturation}
& $W_2$
& 0.00073 & 0.0037 & 0.0074 & 0.018 & 0.036 & 0.074 & 0.096 & 0.11 & 0.12 & 0.12 \\
& \textbf{Thm.~1}
& \textbf{0.00073} & \textbf{0.0037} & \textbf{0.0075} & \textbf{0.019} & \textbf{0.039} & \textbf{0.090} & \textbf{0.12} & \textbf{0.17} & \textbf{0.24} & \textbf{79} \\
\addlinespace[2pt]

\multirow{2}{*}{Patch warp}
& $W_2$
& 0.00034 & 0.0017 & 0.0034 & 0.0082 & 0.015 & 0.028 & 0.038 & 0.070 & 0.12 & 0.18 \\
& \textbf{Thm.~1}
& \textbf{0.00034} & \textbf{0.0017} & \textbf{0.0035} & \textbf{0.0089} & \textbf{0.019} & \textbf{0.050} & \textbf{0.21} & \textbf{9.5} & \textbf{260} & \textbf{120} \\

\bottomrule
\end{tabular}}

\end{table}

\begin{table}[ht!]
    \centering
    \caption{Selected context magnitudes from the probabilistic bound comparison in \ref{sec:numerical_prob_bound}. }
    \begin{tabular}{@{}lrrrrr@{}}
    \toprule
    Perturbation
    & $\|\Delta c\|_F$
    & $\hat Q(A_\tau)$
    & Thm.~1 + Thm.~2
    & Thm.~1 + Cor.~1
    & Meas.~$W_2$ + Cor.~1 \\
    \midrule

    \multicolumn{6}{@{}l}{\textbf{Matched context magnitude $\approx 91.3$}} \\
    \addlinespace[3pt]
    Zoom           & 91.3 & 94.9\% & 51.3\% & 82.0\% & 85.6\% \\
    Contrast       & 91.3 & 95.5\% & 59.8\% & 83.8\% & 87.4\% \\
    Brightness     & 91.4 & 95.6\% & 67.8\% & 83.2\% & 88.1\% \\
    Saturation     & 91.3 & 95.8\% & 68.9\% & 86.9\% & 88.4\% \\
    Gaussian blur  & 91.2 & 95.9\% & 66.1\% & 79.9\% & 87.9\% \\
    Pixel noise    & 91.3 & 95.7\% & 66.8\% & 77.2\% & 88.6\% \\
    \midrule

    \multicolumn{6}{@{}l}{\textbf{Matched context magnitude $\approx 180$}} \\
    \addlinespace[3pt]
    Zoom           & 180 & 93.1\% & 6.6\%  & 60.6\% & 76.0\% \\
    Contrast       & 181 & 95.2\% & 22.7\% & 68.7\% & 82.4\% \\
    Brightness     & 180 & 94.6\% & 32.4\% & 62.9\% & 83.6\% \\
    Saturation     & 180 & 94.6\% & 37.1\% & 74.0\% & 83.5\% \\
    Gaussian blur  & 180 & 95.7\% & 11.8\% & 35.1\% & 84.4\% \\
    Pixel noise    & 180 & 95.2\% & 0.0\%  & 0.0\%  & 85.4\% \\
    \midrule

    \multicolumn{6}{@{}l}{\textbf{Matched context magnitude $\approx 254$}} \\
    \addlinespace[3pt]
    Zoom           & 253 & 89.9\% & 0.0\% & 30.5\% & 65.6\% \\
    Contrast       & 253 & 95.0\% & 0.0\% & 51.4\% & 78.0\% \\
    Brightness     & 254 & 93.6\% & 0.0\% & 36.4\% & 78.6\% \\
    Saturation     & 254 & 93.4\% & 1.3\% & 48.7\% & 78.9\% \\
    Gaussian blur  & 254 & 95.1\% & 0.0\% & 0.0\%  & 81.4\% \\
    Pixel noise    & 253 & 94.9\% & 0.0\% & 0.0\%  & 82.6\% \\
    \bottomrule
\end{tabular}

    \label{tab:table_context_mass_certificate}
\end{table}

\end{document}